%% file: main.tex
\documentclass[11pt]{raijin}
\usepackage{amssymb}
\usepackage{amsmath}
\usepackage{todonotes}
\usepackage{wrapfig}
\usepackage{url}
\usepackage[backend=biber,style=numeric-comp,sorting=none,maxbibnames=30,minbibnames=10]{biblatex}
\AtBeginBibliography{\hypersetup{urlcolor=rjtext}}
\usepackage{float}

\usepackage{listings}

\definecolor{codebg}{HTML}{F3F1EC}
\definecolor{codekey}{HTML}{E60033}
\definecolor{codestr}{HTML}{15151A}
\definecolor{codecom}{HTML}{6B6A66}
\definecolor{codeframe}{HTML}{DBD9D3}

\lstdefinestyle{codebase}{
  basicstyle=\ttfamily\small,
  backgroundcolor=\color{codebg},
  frame=single,
  rulecolor=\color{codeframe},
  framesep=4pt,
  breaklines=true,
  breakatwhitespace=true,
  columns=fullflexible,
  keepspaces=true,
  showstringspaces=false,
  tabsize=2,
  captionpos=b,
  keywordstyle=\color{codekey},
  stringstyle=\color{codestr},
  commentstyle=\color{codecom}\itshape,
}
\lstdefinelanguage{json}{
  morestring=[b]",
  morestring=[d]',
  literate=
   *{:}{{{\color{codekey}{:}}}}{1}
    {,}{{{\color{codekey}{,}}}}{1}
    {\{}{{{\color{codekey}{\{}}}}{1}
    {\}}{{{\color{codekey}{\}}}}}{1}
    {[}{{{\color{codekey}{[}}}}{1}
    {]}{{{\color{codekey}{]}}}}{1},
}

\lstdefinelanguage{yaml}{
  keywords={true,false,null,True,False,Null,yes,no,on,off},
  sensitive=true,
  comment=[l]{\#},
  morestring=[b]',
  morestring=[b]",
  literate=
   *{:}{{{\color{codekey}{:}}}}{1}
    {-}{{{\color{codekey}{-}}}}{1},
}

\newif\ifanonymous\anonymousfalse

\definecolor{rjlead}{HTML}{1F6FE0}
\newcommand{\rjcube}[1]{\textcolor{#1}{\rule[0.08em]{0.5em}{0.5em}}}
\newcommand{\rjcore}{\kern0.3em\rjcube{rjred}}
\newcommand{\rjleadmark}{\kern0.3em\rjcube{rjlead}}
\newcommand{\rjalum}{\textsuperscript{*}}
\newcommand{\rjintern}{\textsuperscript{\ddag}}
\newcommand{\rjboth}{\kern0.3em\rjcube{rjred}\kern0.15em\rjcube{rjlead}}

\newcommand{\raiden}{Raiden\xspace}
\newcommand{\raidensim}{Raiden-Sim\xspace}
\newcommand{\pizf}{$\pi_{0.5}$\xspace}
\newcommand{\qwenvla}{Foundry-Qwen3VLA\xspace}
\newcommand{\cosmospolicy}{Cosmos3-Edge-Policy\xspace}
\newcommand{\flexpi}{Flex-$\pi$\xspace}

\newcommand{\aspire}{ASPIRE\xspace}

\urldef{\raidenWebsite}\url{https://raiden.tri.global}
\newcommand{\raidenlink}{\ifanonymous(link omitted for review)\else\raidenWebsite\fi}
\DeclareRobustCommand{\rjmetaurl}[1]{{\hypersetup{urlcolor=rjtext}\url{#1}}}
\DeclareRobustCommand{\rjmetalink}[2]{{\hypersetup{urlcolor=rjtext}\href{#1}{\nolinkurl{#2}}}}

\title{Raiden: Multi-Modal Data Collection and Digital-Twin Policy Evaluation for Bimanual YAMs}
\runninghead{Raiden \textperiodcentered{} Toolkit, Simulation, and Benchmark}

\ifanonymous
\author[]{Anonymous Authors}
\logo{}
\headright{}
\else
\author[\dagger]{TRI Raiden Team}
\affiliation[]{Toyota Research Institute}
\fi

\abstract{%

Progress in robot learning relies on collecting demonstrations and
evaluating policies, and both demand substantial engineering
effort before producing results. We present \raiden, an
open-source toolkit for bimanual YAM arms that lowers this cost
on both sides. For data collection, it handles camera calibration, multi-modal
perception, and teleoperation. For evaluation, it provides policy
serving, controlled initial conditions, scoring, and
statistically rigorous comparisons. We also present its
counterpart, \raidensim, which runs the same pipeline unchanged on a
digital twin of the station, so operators can collect
demonstrations without robot hardware and policies can be
evaluated automatically. We release the twins already tuned to
their real stations, along with a benchmark of nine bimanual
tasks, each with 200 teleoperated demonstrations. We evaluate
two vision-language-action models (VLAs), two world-action
models (WAMs), and an agentic vision-language model (VLM) system
on all nine tasks, in and out of distribution, totaling 3{,}150
real rollouts, each repeated in simulation from the same initial
condition. Without any simulation finetuning or
co-training, the twins agree strongly with real evaluation, with
a mean per-task Pearson $r$ of 0.82 for in-distribution initial conditions and 0.86 out
of distribution. Pooled over all tasks, the twins also rank the five policies
in the same order as the real evaluation. This suggests that
\raidensim can identify the most promising policies before
real-robot evaluation.
Beyond evaluation, the twins let slow agentic systems produce training data for fast policies. Finetuning a VLA on the agent's successful rollouts in simulation raises its real-robot success rate from 13\% to 30\% while running 9$\times$ faster than the agent.
}
\date{December 21, 2026}
\ifanonymous\else\metadata[Project page]{\rjmetalink{https://raiden.tri.global}{raiden.tri.global}}
\metadata[Code]{\rjmetalink{https://github.com/TRI-ML/raiden}{github.com/TRI-ML/raiden}}
\metadata[Simulation]{\rjmetalink{https://github.com/TRI-ML/raiden-sim}{github.com/TRI-ML/raiden-sim}}
\metadata[Data]{\rjmetalink{https://huggingface.co/collections/TRI-ML/raiden}{huggingface.co/collections/TRI-ML/raiden}}\fi

\begin{document}
\maketitle
\vfill
\noindent{\scriptsize\color{rjdim}$^{\dagger}$See page~\pageref{sec:authors} for the full author list.\par}
\newpage

\input{01_introduction}
\input{07_related_work}
\input{02_framework}
\input{04_simulation}
\input{03_dataset}
\input{05_baselines}
\input{06_experiments}
\input{08_conclusions}

\section*{Authors}
\phantomsection\label{sec:authors}

{\raggedright
\mbox{Anthony Liang\rjcore},
\mbox{Isabella Huang\rjcore},
\mbox{Shun Iwase\rjalum\rjcore},
\mbox{Muhammad Zubair Irshad\rjcore},
\mbox{Arsh Tangri\rjcore},
\mbox{Chen Xu\rjcore},
\mbox{Ge Yan\rjintern\rjcore},
\mbox{Basile Van Hoorick\rjcore},
\mbox{Swati Gupta\rjcore},
\mbox{Haruki Nishimura\rjcore},
\mbox{John Shepherd\rjcore},
\mbox{Jonathan Yao\rjcore},
\mbox{Patrick Tree Miller\rjalum\rjcore},
\mbox{Aijia Yang\rjintern\rjcore},
\mbox{Thomas Deng},
\mbox{Cameron Omid Smith\rjintern},
\mbox{Derick Seale},
\mbox{Rodolfo Bravo},
\mbox{Emma Dixon},
\mbox{Thomas Nong},
\mbox{Nicolas Espinosa-Dice\rjintern},
\mbox{Edwardo Martinez},
\mbox{Pavel Tokmakov},
\mbox{Vitor Campagnolo Guizilini\rjleadmark},
\mbox{Masha Itkina\rjleadmark},
\mbox{Krishna Murthy Jatavallabhula\rjboth},
\mbox{Sergey Zakharov\rjboth}.\par}

\medskip
{\small\color{rjdim}\rjcube{rjred}~core contributor\qquad\rjcube{rjlead}~project lead\par
\textsuperscript{*}Work done while at Toyota Research Institute.\qquad
\textsuperscript{\ddag}Work done during an internship at Toyota Research Institute.}

\section*{Acknowledgments}

Raiden 2.0 would not have been possible without the support of multiple teams and individuals at TRI.

We thank Max Bajracharya for managing the team and providing guidance throughout the project.

Cody Simpson created high-quality replicas of the objects, and Yukinori Kurahashi helped create high-quality GS environments.

Sean Curtis, Rick Cory, and Ganesh Arivoli provided valuable feedback on simulation tuning.

We also thank Zheyuan Hu for converting ABC-130K and MolmoAct2 into the common format used to pretrain \pizf, and Jeannette Bohg for providing a VR controller implementation.

\printbibliography

\input{appendix}

\end{document}

%% file: 01_introduction.tex
\section{Introduction}
\label{sec:intro}

\input{figures/teaser_block}

The performance of robot learning approaches critically relies on the infrastructure and implementation details on how training data was collected and processed, and on how the resulting methods are evaluated. Both these require substantial engineering efforts that prior work largely eschews.
Recording even a single demonstration first requires assembling the hardware, calibrating the cameras, and building tooling for recording, conversion, and debugging.
Evaluating a policy on hardware requires its own infrastructure,
from policy serving to controlled initial conditions and
scoring. Because real rollouts are few and their outcomes noisy,
telling two policies apart also requires careful statistical
comparison~\cite{atreya2025roboarena,polaris,lbm}.

\textbf{To lower the infrastructure cost of both data collection and evaluation, we present \raiden, an open-source toolkit for the widely used YAM arm platform}~\cite{abc,molmoact2} (\Cref{fig:twins}).
\raiden handles camera calibration, multi-modal perception, and teleoperation in a single tool, so researchers can start collecting data without building their own infrastructure.
On the evaluation side, \raiden also provides infrastructure for serving policies, resetting initial conditions, scoring rollouts, and ranking policies with statistically rigorous sequential comparisons~\cite{snyder2025step,snyder2026nscore,badithela2026anyrank}.

\textbf{We also release its simulation counterpart, \raidensim, which runs the same pipeline unchanged on a digital twin of the real YAM station.} Using \raidensim, operators can teleoperate and collect demonstrations without robot hardware, and policies can be evaluated automatically, without manual scene resets or scoring. In general, simulated evaluation tracks real performance only after simulation co-training~\cite{polaris} or careful real-to-sim tuning~\cite{li24simpler,real2simeval,simfoundry,abc}
that must be redone for every setup. In \raidensim, we have already done this tuning, so simulated outcomes track real ones without any simulation co-training.

We also release nine challenging benchmark tasks, each with a
hand-built digital twin. Tuned to their real stations, these twins can help improve robot policies in two ways:

\begin{itemize}[leftmargin=1.2em, topsep=2pt]
  \item \textbf{Predicting real performance.} Can \raidensim's
  twins predict which policies perform best on real hardware
  \emph{zero-shot}, without any co-training on simulation data?
  If so, policies can be iterated on and screened in
  simulation, with real-robot evaluation reserved for the most
  promising ones (\Cref{sec:exp-correlation}).
  \item \textbf{Improving real policies with agentic rollouts.} Agentic systems solve some manipulation tasks without demonstrations by
  having a frontier vision-language model (VLM) call perception
  and motion tools step by step~\cite{aspire}, but they run too
  slowly for real-time deployment. A twin can run them
  unattended and in parallel. Can their successful rollouts in
  simulation be used to finetune trained policies so that they
  perform better on the real robot~\cite{scalingup,mimicgen}?
  If so, a slow agent becomes a source of training data,
  improving real-robot policies without additional
  teleoperation or robot time (\Cref{sec:aspire-data}).
\end{itemize}

To enable both, and to support future work in robot learning, we contribute the following:
\begin{enumerate}
  \item \raiden and \raidensim (\Cref{sec:framework,sec:sim}), an open-source toolkit for YAM arms with camera calibration, 3D perception, and teleoperation, and a simulated station that runs the same pipeline.
  \item A benchmark (\Cref{sec:benchmark}) of nine bimanual tasks, each with 200 demonstrations, a digital twin, and banks of in-distribution (ID) and out-of-distribution (OOD) initial conditions (ICs).
  \item A real study of five policies on nine tasks, all of which are also evaluated in simulation (\Cref{sec:baselines,sec:experiments}). Zero-shot, the twins rank the five policies in the same order as the real evaluation on held-out ICs (mean per-task Pearson $r = 0.78$).
  \item A protocol for distilling an agent's simulated successes into a VLA (\Cref{sec:aspire-data}).
\end{enumerate}

%% file: figures/teaser_block.tex
\begin{figure*}[t]
  \centering
  \includegraphics[width=\textwidth]{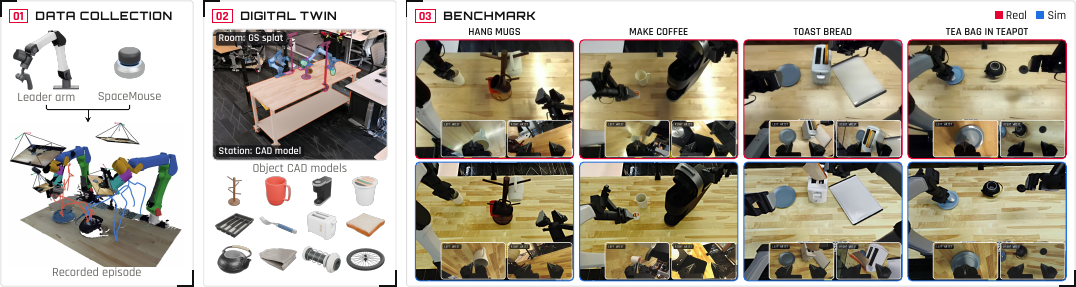}
  \caption{
  \textbf{\raiden takes a bimanual YAM station from camera calibration to closed-loop rollouts, real or simulated, and its tuned twins rank policies zero-shot in the same order as the real evaluation.}
\textbf{(01)~Data collection.} Each station pairs two 6-DoF YAM arms with a scene camera, an ego camera, and a wrist camera on each arm. Every episode records calibrated multi-camera RGB, stereo depth, extrinsics, and joints. The visualizer shows a real episode, with depth from the four cameras fused into one
colored point cloud, the camera frusta, the robot state, and the end-effector paths.
\textbf{(02)~The digital twin.} CAD models of the \emph{HangMugs} station, its table, camera mounts, arms, and objects (highlighted) are composited into a Gaussian-splat scan of its room, beside CAD models of benchmark objects. \textbf{(03)~Real and simulated rollouts.} Four of the benchmark tasks are shown mid-episode from the ego camera with the two wrist cameras inset. \textbf{Red} frames show a \flexpi rollout on a station, and \textbf{blue} frames show its recorded commands replayed in the twin from the same initial condition at the same moment.}
  \label{fig:twins}
\end{figure*}

%% file: 07_related_work.tex
\section{Related Work}
\label{sec:related}

\paragraph{Data collection toolkits and datasets}
Low-cost teleoperation systems such as ALOHA~\cite{act}, GELLO~\cite{gello}, and UMI~\cite{umi}, together with frameworks such as LeRobot~\cite{lerobot}, made data collection widely accessible.
Large open datasets followed, including Open X-Embodiment~\cite{openx}, BridgeData~V2~\cite{bridgedatav2}, DROID~\cite{droid}, and AgiBot World~\cite{agibotworld}.
Two were collected on YAM arms: MolmoAct2~\cite{molmoact2} and ABC-130K~\cite{abc}, the latter with 3{,}553 hours over 195 tasks.
\raiden is a toolkit for the same arm platform.
It covers calibration, stereo depth, teleoperation, recording, and conversion in one tool, records calibrated multi-modal episodes, and runs unchanged against a simulated station.
To our knowledge, no existing toolkit covers this full pipeline.

\paragraph{Policy evaluation}
RoboArena~\cite{atreya2025roboarena}, AutoEval~\cite{autoeval}, and RoboDojo~\cite{robodojo} scale real-world evaluation through distributed evaluation, automated resets, and standardized cells, and learned reward models such as Robometer~\cite{robometer} could automate rubric scoring.
Simulation benchmarks~\cite{libero,colosseum,robolab,robocasa,rlbench,calvin,maniskill3,robotwin2} are cheap, but their scores often do not reflect real-world performance for policies trained on real data~\cite{li24simpler,polaris}.
Action-conditioned video models are a promising evaluator~\cite{ctrlworld,veoeval,worldmodeleval}, but open ones do not yet give reliable long-horizon predictions, especially out of distribution~\cite{polaris}.
Real-to-sim evaluation recreates the real scene and ranks policies trained on real-robot demonstrations zero-shot~\cite{li24simpler,real2simeval,simfoundry,abc,gsworld,robotarenainf} or after simulation co-training~\cite{polaris}, all with RGB-only policies.
Following this line of work, we adopt the Pearson and MMRV metrics of SIMPLER~\cite{li24simpler} and the evaluation protocol of LBM~\cite{lbm}, and evaluate zero-shot on held-out ICs shared by the station and its twin.
Our twins are part of the same toolkit that collects the data, and the policies we evaluate include ones that use depth and camera calibration as well as an agentic system.

\paragraph{Real-to-sim reconstruction}
Real-to-sim asset creation is improving quickly~\cite{rialto,urdformer,robogsim,scalablereal2sim,splatsim,real2render2real}, driven by better 3D reconstruction~\cite{3dgs,2dgs} and by the growing 3D reasoning of VLMs such as Astra~\cite{astra}.
RecGen~\cite{recgen} reconstructs multiple objects from sparse RGB-D views, ZeroGrasp~\cite{zerograsp} reconstructs shapes for grasping, and SceneSmith~\cite{scenesmith} generates simulation-ready scenes with VLM agents.
Our twins are built and tuned by hand (\Cref{sec:sim}), so their agreement with hardware is a best-case reference for these automatic methods.

\paragraph{Policy classes and 3D inputs}
Vision-language-action models (VLAs) augment a pretrained vision-language model (VLM) with an action head~\cite{openvla,pi0,pi05,lbm,vlafoundry,gr00t}, whereas world-action models (WAMs) build on pretrained video models and jointly predict future observations and actions~\cite{cosmos3,flexpi,wamzeroshot,fastwam,clam}.
Most such policies consume RGB only.
DP3~\cite{dp3} acts on point clouds, Spatial Forcing~\cite{spatialforcing} aligns VLA features with 3D representations, BIND~\cite{bind} binds 3D actions to 2D image features through the camera geometry, and \flexpi~\cite{flexpi} adds pointmaps and DINOv3 features to a WAM as optional streams.
Agentic systems instead let a frontier VLM write robot programs~\cite{capx}, call perception and motion tools~\cite{aspire}, or output end-effector targets directly~\cite{astranomy,roboprobe}.
\raiden records the depth, pointmaps, and calibration that the 3D methods need, and our benchmark compares these policy classes on the same tasks and ICs.

\paragraph{Simulated data for policy learning}
MimicGen~\cite{mimicgen} multiplies human demonstrations in simulation, and Scaling Up and Distilling Down~\cite{scalingup} distills language-guided simulated data collection into a visuomotor policy.
DAgger~\cite{dagger} reduces the compounding errors of behavior cloning by retraining on expert labels for the states the policy visits, and HG-DAgger~\cite{hgdagger} lets a human expert take over when the policy drifts.
We use an agent as the demonstrator inside twins of real tasks and test the distilled policy on hardware (\Cref{sec:aspire-data}).
\raiden also records human takeovers on the station and in \raidensim (\Cref{sec:dagger-tool}).

%% file: 02_framework.tex
\section{The Raiden Toolkit}
\label{sec:framework}

\raiden is an open-source toolkit for running a bimanual YAM station, exposed as one command-line tool.
It calibrates the cameras, records teleoperated episodes, and serves policies for closed-loop rollouts.
Our station has two 6-DoF YAM arms, a scene camera, an ego camera, and a wrist camera on each arm. ZED and RealSense cameras can fill any of these roles.

\paragraph{Control}
We support three control modes: leader-follower teleoperation, SpaceMouse control, and VR hand controllers. The SpaceMouse and VR controllers drive the follower through manipulability-aware inverse kinematics (IK; PyRoki~\cite{pyroki}, J-PARSE~\cite{jparse}).

\paragraph{Calibration}
Our stations are equipped with custom-designed, 3D-printable
ArUco marker boards pinned to their bases. We use FiDex
calibration~\cite{smith2026fiducial} to estimate the scene and
ego-camera poses, the transformation between the arm bases, and
each wrist camera's hand-eye transformation. Calibration is
repeated each session, and recording is blocked if a camera has
moved. Calibration also makes real evaluation
repeatable. \raiden projects each IC's target object poses into
the camera view, so operators can reset scenes to the same
initial conditions across rollouts, sessions, and the matching
simulated evaluation. As an alternative to FiDex, we support
ChArUco-based hand-eye calibration, which requires placing a
calibration board on the table.

\paragraph{Depth}
We support multiple depth backends, including RealSense IR, ZED SDK stereo, and learned stereo depth models such as Fast Foundation Stereo~\cite{ffs} and MMstereo~\cite{tristereo}. Learned stereo models give higher-quality depth than the sensor backends, especially under lighting changes and on dark, thin, reflective, or specular objects.

\paragraph{Policies and corrections}
\raiden runs closed-loop rollouts on a station or in \raidensim through the same interface.
The operator can take over at any moment with the leader arms or a SpaceMouse, as in HG-DAgger~\cite{hgdagger}, and every step records who was in control.
\Cref{app:toolkit} details each component and lists the commands.

%% file: 04_simulation.tex
\section{Raiden-Sim and the Digital Twins}
\label{sec:sim}

\raidensim replaces the station's arms and cameras with simulated ones exposed through the same hardware interface, so the commands for teleoperation, recording, replay, and policy serving run unchanged. The four cameras render at their calibrated poses with full pinhole intrinsics, in MuJoCo (OpenGL) or Filament for real-time use and in Blender Cycles for photorealistic evaluation.
\Cref{app:sim} details the simulated station and the twins' assets. \Cref{fig:tasks} shows the twins of all nine tasks next to the real scenes.

\paragraph{Twins}
To build the digital twins, we 3D-scanned each station, including the table and camera mounts, and the task objects with an Artec Leo. We cleaned the scans into CAD models and weighed every object. We captured each station's surroundings as a Gaussian splat with an XGRIDS PortalCam and composited it with the rendered station by depth, with per-station lighting and white balance fitted to real frames.

\paragraph{Real-to-sim tuning protocol}
\label{par:tuning}

We tuned the twins in two stages, first open-loop and then
closed-loop.
First, we replayed demonstrations with their recorded commands
and tested single contacts on benches, which fixes the physics
and collision models before any policy runs.
Then, we ran the trained policies (\Cref{sec:baselines}) on 10
development (dev) ICs per task and looked for steps that succeed
on hardware but could not succeed in simulation, such as a
coffee pod that could not seat in its holder or a utensil flung
out of a closing grasp.
We made changes primarily for physical plausibility, so that every step that succeeds on hardware could also succeed in the twin. When several plausible settings remained, we preferred the one that agreed better with real results on the dev ICs.
The agreement holds beyond the ICs used for tuning. The mean
per-task correlation is 0.83 on the held-out ID ICs (25--30 per
task, the real-evaluation ICs outside the dev set) and 0.86 on
the OOD ICs, which were never used for tuning
(\Cref{sec:exp-correlation}). \aspire, the only policy never used for tuning, is included in both.
Because the twins were built and tuned by hand, this agreement
is a best-case reference for automatic real-to-sim
pipelines~\cite{recgen,scenesmith}. Details on the real-to-sim tuning are in \Cref{app:tuning}.

%% file: 03_dataset.tex
\section{Raiden Benchmark}
\label{sec:benchmark}

\paragraph{Tasks}
Our benchmark contains nine bimanual tasks collected on three
stations, spanning 31 rigid, articulated, deformable, and
granular objects (\Cref{fig:tasks}). They range from pick-and-place (\emph{HangMugs},
\emph{SortUtensils}) and coordinated bimanual placement
(\emph{PlaceTeaBagInTeapot}) to contact-rich insertion and tool
use (\emph{MakeCoffee}, \emph{ToastBread}, \emph{BuildSprinkler},
\emph{BikeRotorToolUse}) and deformable and granular manipulation
(\emph{CleanUpSpill}, \emph{SweepBeans}). Each task has 200 successful teleoperated
demonstrations, which also form the finetuning set, and operator
prompts with five paraphrases each for language conditioning,
for 1{,}800 demonstrations in total (22.4\,h, 45\,s on average).
We evaluate all nine tasks on the real stations and in the
twins. \Cref{app:benchmark} describes each task and the station
it was collected on.

\begin{figure*}[t]
  \centering
  \includegraphics[width=\textwidth]{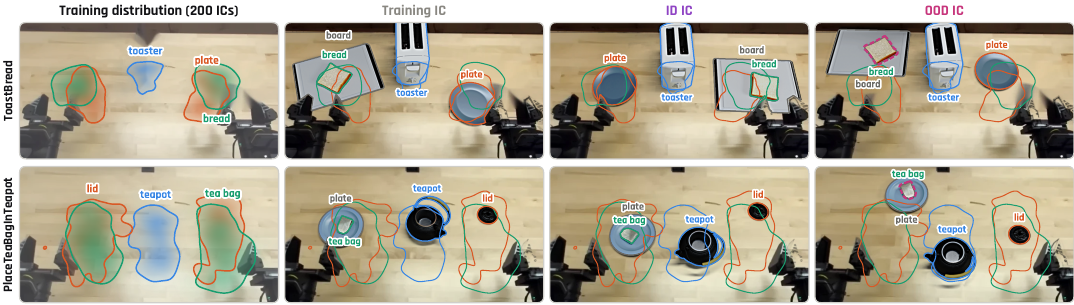}
  \caption{\textbf{Real and simulated evaluation share the same initial conditions, placed inside the demonstrated object positions (ID) or deliberately outside them (OOD).} Initial conditions of \emph{ToastBread} (\textbf{top}) and \emph{PlaceTeaBagInTeapot} (\textbf{bottom}) on a real photo of station A's empty table from the ego camera. \textbf{Left, demonstrated positions.} Where each object was in the 200 training ICs, as a kernel density estimate on the table with the outline of its densest 95\% region (the board and the plate, gray, are placed with the bread and the tea bag). \textbf{Right, example ICs.} A training IC, an ID IC, and an OOD IC, with the twin's objects rendered through the same camera and outlined in their category's color. The OOD IC moves the bread or the tea bag (dashed) at least $k\tau$ from every demonstrated position, outside its 95\% region.}
  \label{fig:benchmark}
\end{figure*}

\paragraph{Initial conditions}
Every task has a bank of 50 in-distribution (ID) and 50 out-of-distribution (OOD) ICs, shared by the real and simulated evaluation.
For each object we fit a kernel density estimate to its positions in the 200 demonstrations and let $\tau$ be the 95th percentile of each demonstrated position's distance to the nearest other demonstration.
ID ICs place every object in the densest region holding 95\% of the demonstrated positions.
OOD ICs move the task's key objects at least $k\tau$ from every demonstrated position, with $k$ set per task between 1 and 2 and $\tau$ between 1.8 and 3.1\,cm (\Cref{fig:benchmark}).
The real evaluation covers both banks for all nine tasks.

\paragraph{Real evaluation}
Each policy runs once per IC on 35 ICs randomly sampled from each bank per task, on the station the task was collected on.
Operators reset the scene to each IC and score the rollout with a task-specific rubric, a checklist of yes/no questions, one per stage of the task (e.g., for \emph{MakeCoffee}, ``Is the lid open?'', ``Is the pod inserted?'', ``Is the mug under the spout?''). We report \emph{rubric progress}, the fraction of questions answered yes, and \emph{success}, whether every question is answered yes.

\paragraph{Simulated evaluation}
Policies trained only on real data run in the twins from the same ICs, with no simulation finetuning or co-training. In place of a human operator, an automated scorer answers the same rubric using privileged simulator state.

\paragraph{Metrics}
Following SIMPLER~\cite{li24simpler}, we measure agreement over policies $i=1,\dots,N$ with real scores $R_i$ and simulated scores $S_i$ by their Pearson correlation $r$ and the mean maximum rank violation (MMRV),
$\mathrm{MMRV} = \frac{1}{N}\sum_{i} \max_{j} |R_i - R_j|\,\mathbf{1}[(S_i < S_j) \neq (R_i < R_j)]$,
the mean worst real gap between policies that simulation misorders ($r\to1$ and $\mathrm{MMRV}\to0$ are ideal).
Both are computed per task on mean rubric progress and averaged over tasks.

%% file: 05_baselines.tex
\section{Baselines and Training}
\label{sec:baselines}

We evaluate five policies from three paradigms: two VLAs, two WAMs, and one agentic system. The VLAs and WAMs take the ego and both wrist cameras, the joint state, and the text instruction as input, and \flexpi also takes pointmaps and DINOv3 features. The agentic system uses RGB, ego-camera depth, the camera calibration, and the end-effector state.
\Cref{app:baselines,app:training} give the architectures and training settings.

\paragraph{VLAs}
\pizf~\cite{pi05} pairs a 2B PaliGemma VLM with a 300M flow-matching action expert, and we train all of its parameters, starting from \texttt{pi05\_base}.
\qwenvla follows VLA Foundry~\cite{vlafoundry} and pairs a fully finetuned Qwen3-VL-2B~\cite{qwen3vl} with a 24-layer flow-matching action transformer (2.85B parameters in total).

\paragraph{WAMs}
\cosmospolicy is the policy mode of Cosmos~3 Nano~\cite{cosmos3}, a 16B omnimodal world model that predicts actions and video tokens jointly.
\flexpi~\cite{flexpi} is a 6B multi-stream WAM.
Its visual trunk, initialized from Wan-2.2-5B, and its 1B action expert jointly generate an action chunk and future RGB, pointmap, and DINOv3~\cite{dinov3} latents.
Its pointmaps are computed from \raiden's stereo depth with the camera intrinsics.

\paragraph{Agentic policy}
\aspire's System~2~\cite{aspire} runs GPT-6.2 Astra~\cite{astra} at low reasoning effort as a coding agent, using tools for observation, segmentation, RGB-D object localization, IK motion, and gripper control.
It plans, executes, and checks motions until it reports the task done.
We replace only its robot layer with \raiden's station interface.
Its station profile carries the calibrated arm bases and ego camera, and depth comes from MMstereo on the ego camera's stereo pair, rendered in simulation.
An episode is limited to 360\,s of model and motion time.
\aspire is the only agentic system we evaluate.

\paragraph{Training}
The four trained policies are first pretrained on two open YAM datasets, ABC-130K~\cite{abc} and MolmoAct2~\cite{molmoact2} ($\sim$163k episodes, 4.3k hours); the mixture and settings differ per policy (\Cref{sec:pretraining,app:training}).
Each is then finetuned for 10 epochs as one multi-task policy on all nine tasks' demonstrations, on real data only.

%% file: 06_experiments.tex
\section{Experiments and Discussion}
\label{sec:experiments}

\begin{figure*}[t]
  \centering

  \includegraphics[width=\linewidth]{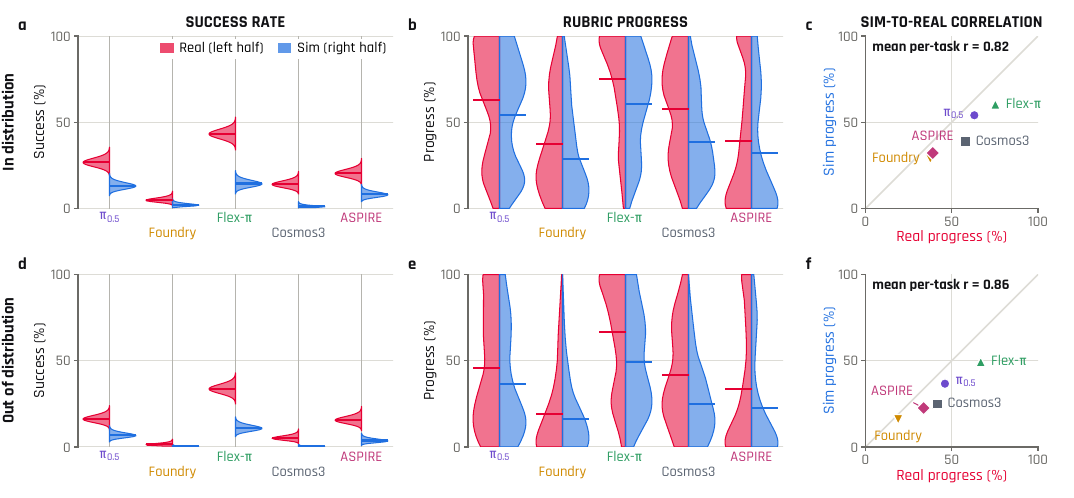}
\caption{\textbf{\boldmath Without any training in simulation,
the twins agree with real evaluation within each task (mean
per-task $r = 0.82$ ID, $0.86$ OOD) and, pooled over tasks, rank
all five policies in the same order.}
Each policy runs on the real stations and in \raidensim from the
same initial conditions (35 per task), pooled over all nine
tasks; top row in distribution (ID), bottom row out of
distribution (OOD).
Violins show \textbf{real} rollouts on the left half and \textbf{simulated} ones
on the right; ticks mark means.
\textbf{(a, d)~Success rate,} as the posterior
Beta$(1{+}s,\,1{+}n{-}s)$ of the pooled rate; a rollout succeeds
when it completes every rubric stage.
\textbf{(b, e)~Rubric progress,} the fraction of stages completed per
rollout.
\textbf{(c, f)~Sim-to-real correlation.} Each policy's mean progress on the stations ($x$) and in
\raidensim ($y$); the diagonal marks sim${}={}$real.
The inset $r$ is the Pearson correlation over the five policies
within each task, averaged over the nine tasks.}
  \label{fig:main-results}
\end{figure*}

We discuss the two ways that \raidensim can help improve robot
policies, with all real-robot evaluations run through \raiden.
\Cref{sec:exp-correlation} tests whether simulated evaluation
predicts real performance, using paired real and simulated
rollouts of five policies on all nine tasks.
\Cref{sec:aspire-data} tests whether successful agentic rollouts
in the twins improve trained policies on the real robot.

\subsection{Predicting Real Performance with \raidensim}
\label{sec:exp-correlation}

Simulation is useful for policy development only if it predicts
how policies will perform on hardware. Prior real-to-sim
evaluations reach this only after co-training policies on
simulation data~\cite{polaris} or tuning the simulator to each
setup~\cite{li24simpler,real2simeval,simfoundry,abc}.
We measure how well \raidensim's tuned twins predict real performance zero-shot, for policies trained only on real data, on both in-distribution (ID) and out-of-distribution (OOD) ICs.

\Cref{fig:main-results} compares real and simulated evaluations
of five policies on all nine benchmark tasks, from the same ID and OOD
ICs. Detailed per-task results are in \Cref{app:results-sim-real}.

\textbf{Zero-shot, the twins rank the policies in the same order
as the real evaluation.}
Pooled over tasks, the twins order the five policies as the
real evaluation does: \flexpi $>$ \pizf $>$ \cosmospolicy $>$
\aspire $>$ \qwenvla.

\textbf{Sim-real agreement also holds within individual tasks.} The mean per-task correlation between
simulated and real progress over all five policies is
$r = 0.82$ in distribution (90\% bootstrap
interval 0.72--0.85; MMRV 0.078) and $r =
0.86$ out of distribution (0.78--0.88; MMRV 0.042), and the
twins order 86\% and 88\% of policy pairs correctly. This
includes \aspire, which was not used in simulation tuning
(\Cref{sec:sim}).

However, scores are consistently lower in the twins. The five policies reach
67--86\% of their real progress (60--84\% OOD), and the gap
varies widely by task, so absolute scores should not be compared
across tasks.

\textbf{Sim-real correlation is also robust to the rendering backend.}
We repeat the in-distribution evaluation of four tasks under
five rendering configurations, varying only the renderer and
background while holding physics, ICs, and policies fixed.
Absolute progress drops with simpler rendering (from 61\% with
our default path-traced Cycles to 48\% with MuJoCo's OpenGL
rasterizer), but the correlation with real evaluation stays at
$r = 0.88$--$0.91$ across configurations, and the policy ranking
is essentially unchanged (\Cref{fig:render-backend,app:render-backend}). Rendering fidelity thus affects absolute scores but not which policies look best, so a lighter renderer can still be used to compare policies.

\subsection{Improving Real Policies with Agent Rollouts in \raidensim}
\label{sec:aspire-data}
Agentic systems built on frontier VLMs can solve manipulation tasks without demonstrations by writing robot programs or calling perception and motion tools~\cite{capx,aspire,astranomy,roboprobe}, but they act slowly.
A median \aspire episode takes 83\,s of model time.
Earlier work generates demonstrations in simulation with scripted or language-guided data collection and distills them into a fast visuomotor policy~\cite{mimicgen,scalingup}.
We test whether the same can be done with an agent inside the twins of real tasks, so that the distilled policy improves on the real station without additional teleoperation.

We use the \emph{SortUtensils} task, where \aspire is the strongest policy on hardware and succeeds on 49\% of the held-out ICs in the twin (\Cref{fig:main-results}).
\aspire runs in \raidensim from ICs sampled in the task's OOD region, none of which appear in the OOD bank used for evaluation.
Each fully successful rollout becomes a training episode in the format of the real demonstrations.
The student is \pizf finetuned from its multi-task checkpoint on the real demonstrations plus these episodes.
The control is finetuned for the same number of steps on the real demonstrations only, so any difference between the two comes from the added data.
Both are evaluated on 40 OOD ICs on the real station.

\begin{figure}[t]
  \centering
  \includegraphics[width=0.6\linewidth]{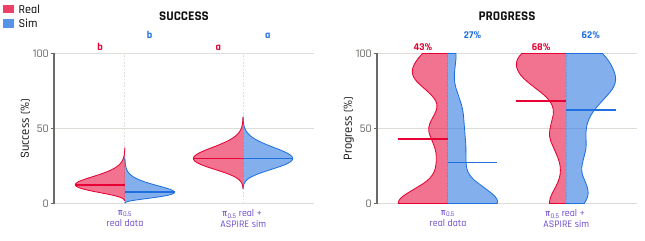}
  \caption{\textbf{Finetuning on \aspire's simulated successes more than doubles \pizf's real success rate.} \emph{SortUtensils}, 40 OOD ICs on the \textbf{real station} (left halves, red) and, zero-shot, in the \textbf{twin} on the same ICs (right halves, blue), for \pizf finetuned on real data only and on real data plus \aspire's simulated successes. \textbf{Left, success rate:} the Beta$(1{+}s, 1{+}n{-}s)$ posterior, with a tick at the observed rate (13\% and 30\% on the station, 8\% and 30\% in the twin). \textbf{Right, rubric progress:} one value per rollout, with a tick at the mean and its value above (43\% and 68\% on the station, 27\% and 62\% in the twin). In success, policies that share a letter are not separated at the 90\% confidence level by STEP~\cite{snyder2025step}.}
  \label{fig:aspire}
\end{figure}

\textbf{Co-training on the agent's simulated rollouts substantially
improves the student on the real robot.}
Real success rises from 13\% (5 of 40 ICs) to 30\% (12 of 40), a
2.4$\times$ increase, and mean rubric progress rises from 43\% to
68\% (\Cref{fig:aspire}).
In the twin, the student succeeds on 30\% of the OOD ICs and the
control on 8\%, the same ordering as on hardware.
The student reaches about two thirds of its teacher's real
success (46\%) while running 9$\times$ faster, with a median
successful rollout of 32\,s against 288\,s for \aspire.

%% file: 08_conclusions.tex
\section{Limitations and Next Steps}
\label{sec:conclusion}

\subsection{Limitations}
Because the twins were built and tuned by hand, our results show
what careful real-to-sim matching can achieve, not what automatic
pipelines~\cite{recgen,scenesmith} currently deliver.
Even with this tuning, simulated scores remain lower than real
ones, especially on contact-rich steps, which is why a twin is
best used to compare policies on the same task.
Our evaluation also covers one station per task, and we have not
yet tested whether policy rankings transfer across physical
stations.
Finally, we tested distillation on only one task
(\emph{SortUtensils}) with one student policy. This result shows
that agent rollouts in twins can help, but not yet how broadly.
We also have not tested whether the student picks up cues
specific to simulated images, as ABC observed for
interventions~\cite{abc}, or how \aspire's slow point-to-point
motions, which differ from teleoperated ones, affect what it
learns.

\subsection{Next Steps}

\paragraph{Twins without hand tuning}
Building a twin by hand is the main cost of adding a task. Each
of ours required scanning, CAD cleanup, a Gaussian-splat capture
of the room, and tuning of physics and contact parameters.
Methods that reconstruct objects and scenes from a few
views~\cite{recgen,scenesmith} could replace most of the asset
work, though physical properties such as friction and contact
remain harder to estimate automatically.
The hand-built twins give us a reference for such methods, and
our same benchmark can measure how much sim-real agreement an
automatic pipeline retains.

\paragraph{What do 3D inputs add?}
Most robot policies consume RGB alone, even though steps such as
seating a pod or placing an object at a new position depend on
geometry that depth and calibration describe directly. \raiden
records metric depth, pointmaps, and calibrated extrinsics for
every episode, making this practical to study. Evaluating
\flexpi with and without depth, which its modality dropout
allows, and adding pointmaps to the RGB-only policies would
isolate the effect of 3D inputs from the baselines' other
differences. Agentic systems already depend on 3D to localize
objects and plan motions, so for them the open question is how
much depth quality matters, which \raiden's range of depth
backends makes easy to test.

\paragraph{Policies that feel contact}
Contact-rich steps such as insertion are where the trained policies and the twins are weakest, and vision alone often cannot observe the contact.
OpenTac skins measure normal and shear force at the fingers, and on a bimanual YAM only policies with shear information solved a key insertion task~\cite{opentac}.
The next step is to collect tactile demonstrations on the benchmark tasks at the scale of the visual data and to train the multi-modal baselines with touch as an additional input stream.
OpenTac also provides a MuJoCo model of the skin, which could add touch to the twins.

\paragraph{More training data from twins}
Our distillation experiment suggests that agents running in the
twins can supply useful training data for tasks they solve, and
the most direct next step is to test this on more tasks and with
more student policies. We evaluated only one agentic system,
\aspire, so it would also be worth comparing agents that output
end-effector targets directly~\cite{astranomy,roboprobe}, whose
motions may make them better teachers. For tasks where agents
fail, human corrections collected in the twins with
DAgger~\cite{dagger,hgdagger} could fill the gap
(\Cref{sec:dagger-tool}). Beyond agents, the twins can supply
teleoperated demonstrations and filtered policy rollouts
collected entirely in simulation. We have begun collecting this
data and plan to evaluate how much it improves real-robot
performance.

\paragraph{Evaluation without an operator}
Operator time is still the main bottleneck in real evaluation, since a human has to manually reset each scene and score each rollout. The twins already reduce this load by identifying the most
promising checkpoints before they reach hardware, and learned
reward models~\cite{robometer} could go further by scoring real
rollouts against the rubric automatically.

%% file: appendix.tex
\beginappendix

\section{Toolkit Details}
\label{app:toolkit}

\subsection{Overview}
One command-line tool, \texttt{rd}, covers the workflow from hardware setup to policy-ready data (\Cref{tab:cli}).
Its features are:
\begin{itemize}
  \item \textbf{Flexible control:} leader-follower teleoperation, SpaceMouse end-effector control, or VR hand controllers, bimanual or single-arm (\Cref{sec:control}).
  \item \textbf{Manipulability-aware IK:} PyRoki~\cite{pyroki} and J-PARSE~\cite{jparse} for smooth, singularity-aware control (\Cref{sec:control}).
  \item \textbf{Heterogeneous cameras:} ZED and RealSense cameras mixed freely across scene, ego, and wrist roles (\Cref{sec:hardware}).
  \item \textbf{Automated calibration:} FiDex fiducial calibration re-solved every session, or ChArUco hand-eye and scene-camera calibration (\Cref{sec:calibration}).
  \item \textbf{Multiple depth backends:} RealSense IR, ZED SDK stereo, MMstereo, and Fast Foundation Stereo (\Cref{sec:depth}).
  \item \textbf{Policy-ready output:} LeRobot datasets with synchronized frames, rectified stereo pairs, per-frame extrinsics, and joint states and commands (\Cref{sec:recording,sec:conversion}).
  \item \textbf{Policy evaluation:} closed-loop rollouts on the station or in simulation through the same interface (\Cref{sec:policyeval}).
  \item \textbf{DAgger:} policy rollouts with human takeover and per-sample intervention labels (\Cref{sec:dagger-tool}).
  \item \textbf{Simulation:} \raidensim replaces the physical station through a hardware-backend interface (\Cref{sec:sim,app:sim}).
\end{itemize}
Code and documentation: \raidenlink.

\begin{table}[H]
  \centering
  \small
  \begin{tabularx}{\linewidth}{@{}l X@{}}
    \toprule
    \colhead{Command} & \colhead{Purpose} \\
    \midrule
    \texttt{rd list\_devices}            & Discover cameras and write a starter camera configuration \\
    \texttt{rd calibrate}                & Calibrate all cameras: FiDex (default) or ChArUco hand-eye \\
    \texttt{rd align}          & Re-aim the scene and ego cameras to their reference placement \\
    \texttt{rd teleop}, \texttt{rd record} & Teleoperate; record synchronized episodes \\
    \texttt{rd console}                  & Review demonstrations, correct labels, manage tasks and teachers \\
    \texttt{rd upload}                   & Upload raw episodes to S3 with a checksummed manifest \\
    \texttt{rd convert}                  & Write a LeRobot dataset: synchronized frames, stereo pairs, extrinsics, and joint data \\
    \texttt{rd visualize}, \texttt{rd replay} & Inspect episodes in Rerun; replay them on the arms \\
    \texttt{rd serve}                    & Serve a policy for closed-loop evaluation on the station \\
    \bottomrule
  \end{tabularx}
  \caption{\textbf{The same commands drive the real station and its twin.} Main \texttt{rd} commands. The hardware-facing commands (teleoperation, recording, replay, serving) also run against the simulated station with \texttt{-\kern0pt-sim} (\Cref{sec:sim}).}
  \label{tab:cli}
\end{table}

\subsection{Multi-Modal Inputs}
\label{app:multimodal}
Widely used robot policies, such as \pizf~\cite{pi05}, see only RGB, and other modalities are largely overlooked.
Animals combine several senses, which together give a richer understanding of the world and better predictions of what an action will do.
Dong et al.~\cite{fidelitygap} report the same for WAMs, where vision alone leaves object interactions poorly modeled.
\raiden emphasizes three inputs beyond RGB:
\begin{itemize}
  \item precise camera extrinsics, which place every camera exactly in 3D;
  \item high-quality stereo depth, including an updated MMstereo model~\cite{tristereo} (\Cref{sec:depth});
  \item tactile sensing~\cite{opentac}, which provides contact information that RGB and depth cannot recover (\Cref{sec:tactile}).
\end{itemize}
The extrinsics also let us build twins with matching cameras and keep cameras aligned across stations.
Two of our baselines use these inputs. \flexpi~\cite{flexpi} feeds pointmaps and DINOv3 features to a WAM, and \aspire~\cite{aspire} uses the camera calibration and ego-camera depth (\Cref{sec:baselines}).

\subsection{Stations and Hardware}
\label{sec:hardware}
A station has two YAM 6-DoF follower arms and, for leader-follower control, one leader arm per follower.
ZED and RealSense cameras can be mixed across roles; we recommend a ZED~Mini on each wrist and ZED~2i scene and ego cameras.
Each of our three stations has a scene camera, an ego camera, and one wrist camera per arm.
The base of the left arm defines the world frame.
The arms carry 3D-printable compliant Fin Ray fingers (TPU on a PA6-CF adapter) that conform to object shapes for robust, gentle grasps.
ZED cameras record at $1280\times720$ and 30\,fps.
A three-pedal foot switch starts and stops episodes, labels them, and acts as a soft emergency stop.

\subsection{Teleoperation and Control}
\label{sec:control}
\raiden supports three teleoperation modes.
In leader-follower mode, the followers track the leader arms at 100\,Hz, and the gripper follows the leader's trigger.
In SpaceMouse mode, one SpaceMouse per arm commands end-effector velocities, so no leader arms are needed.
In VR mode, each Meta Quest hand controller moves one arm while its grip is held, and its trigger closes the gripper.
The targets are solved with manipulability-aware IK built on PyRoki~\cite{pyroki}, a kinematic-optimization toolkit, and J-PARSE~\cite{jparse}, which resolves singularities by projecting the Jacobian.
This keeps motion smooth near singular configurations.

\subsection{Calibration}
\label{sec:calibration}
\raiden calibrates camera extrinsics with one of two methods; intrinsics come from the factory calibration.
Each episode stores a copy of the calibration, which the converter turns into per-frame camera poses (\Cref{sec:conversion}).

\paragraph{FiDex}
FiDex~\cite{smith2026fiducial}, the default, uses custom-designed, 3D-printable ArUco marker boards pinned to the arm bases.
From one capture with the arms at home, it solves the scene- and ego-camera poses and the transform between the arm bases; after a wrist camera is remounted, a run through recorded arm poses also re-solves its hand-eye transform.
Because the boards stay on the station, the cameras are re-solved automatically at the start of every recording session, and recording is blocked when a camera is off its reference placement.

\paragraph{ChArUco}
The robot replays five or more poses (7--10 recommended) in front of a ChArUco board~\cite{aruco} placed on the table.
Wrist cameras are calibrated hand-eye~\cite{tsai1989handeye}.
Scene cameras are localized through the left wrist camera and forward kinematics.
Observing the same board with both wrists gives the transform between the arm bases.

\subsection{Depth}
\label{sec:depth}
\raiden supports four depth backends: RealSense active IR stereo, ZED SDK stereo, MMstereo~\cite{tristereo}, and Fast Foundation Stereo~\cite{ffs}.
Datasets keep each ZED camera's rectified stereo pair rather than depth, so the depth backend can be chosen after collection.
We release an updated MMstereo model, improved to handle challenging surfaces such as dark, textureless, thin, reflective, and specular objects, and designed to run in real time.

\subsection{Recording, Metadata Console, and Upload}
\label{sec:recording}
\label{app:recording}
Cameras record at 30\,fps and the robot loop runs at a target of 100\,Hz (about 98\,Hz in our data), all timestamped on the host clock.
For touch, we use OpenTac~\cite{opentac} tactile skins (\Cref{sec:tactile}).
Each episode stores:
\begin{itemize}
  \item the stereo video of each ZED camera (SVO2) and the stream of each RealSense camera;
  \item leader and follower joint states and commands;
  \item a metadata file and a copy of the calibration.
\end{itemize}
At conversion, cameras are aligned to within half a frame, measured joint states are interpolated onto the camera timestamps, and each command holds until the next.
Operators label episodes with the leader's buttons or the pedals, and an emergency stop marks a failure.
A local database links each demonstration to its task, teacher, camera configuration, calibration, and control method.
The metadata console, \texttt{rd console}, is a terminal UI on this database that shows counts per task and teacher.
It lets operators review demonstrations, fix labels, and manage tasks and teachers; label changes reach the episode metadata locally and on S3.
\texttt{rd upload} pushes episodes to S3 and writes a checksummed manifest last, so downstream processing runs once per completed upload.

\subsection{Policy-Ready Output}
\label{sec:conversion}
\texttt{rd convert} writes a LeRobot~\cite{lerobot} dataset, v3.0 by default or v2.1:
\begin{itemize}
  \item synchronized video of every camera, with the rectified right eye of each ZED camera;
  \item per-episode intrinsics and per-frame camera-to-world extrinsics in the left-arm base frame;
  \item measured and commanded joints and end-effector poses;
  \item the language instruction, with the calibration, robot model, and provenance alongside.
\end{itemize}
Wrist-camera extrinsics come per frame from forward kinematics and the hand-eye calibration.
\texttt{rd visualize} shows episodes in Rerun~\cite{rerun}, and \texttt{rd replay} replays them on the arms.
\texttt{rd serve} serves the station to a remote policy.

\subsection{Policy Evaluation}
\label{sec:policyeval}
\raiden serves a policy for closed-loop rollouts on the station or in \raidensim through the same interface.
In simulation, the harness sets each rollout's initial layout and logs ground-truth state for scoring.
On hardware, operators score each rollout with the task's rubric; in simulation, an automated scorer answers the same rubric from the simulator state (\Cref{sec:benchmark}).

\subsection{DAgger Support}
\label{sec:dagger-tool}
\raiden runs any policy on the station and lets the operator take over at any moment, as in HG-DAgger~\cite{hgdagger}.
The operator corrects the robot with the leader arms or a SpaceMouse and then hands control back to the policy.
Every step records whether the policy or the operator was in control, so the corrections can be used directly for finetuning.

\subsection{Task Specification and Episode Metadata}
\label{sec:taskspec}
\label{sec:annotations}
Each task's setup, method, randomization, goal, and objects are defined before collection.
Every task targets 200 successful demonstrations.
Failed episodes are kept with their labels during collection but do not count toward the target.
Each episode records the following:
\begin{itemize}
  \item task, instruction, and success status;
  \item teacher, station, and control method;
  \item camera configuration, duration, and robot and camera rates;
  \item a copy of the calibration.
\end{itemize}

\subsection{Tactile Sensing}
\label{sec:tactile}
\raiden stations can carry OpenTac~\cite{opentac} tactile skins on the gripper fingers.
An OpenTac skin is a flexible PCB with a grid of taxels, a piezoresistive film, and a 3D-printed TPU sheet with one soft bump over every $2\times2$ group of taxels.
The sum of the four readings under a bump gives the normal force and their differences give two shear components, with a range of about 0.1 to 10\,N at the default gain.
A readout board connects over USB, stores the sensor layout, and reads up to $30\times30$ taxels.
A 1{,}024-taxel skin is read at 67 frames per second by raster scanning, and adaptive acquisition gives partial frames at kilohertz rates.
Skins are designed in OpenTac-CAD from an outline of the target surface and ordered as standard flex PCBs, so a pad can be fitted to the YAM gripper fingers.
OpenTac has been used for policy learning on a bimanual YAM, where only policies with shear information reached substantial success on a lock and key insertion task~\cite{opentac}.
Tactile simulation is not yet integrated in our twins.

\section{Raiden-Sim Details}
\label{app:sim}

\subsection{Simulated Station}
\label{sec:sim-station}
\begin{itemize}
  \item \textbf{Arms:} A drop-in arm driver commands MuJoCo~\cite{mujoco} position actuators with the station's PD gains. With \texttt{rd -\kern0pt-sim}, physics runs in real time against the wall clock; policy evaluations step it in lockstep with the policy.
  \item \textbf{Physics engine:} MuJoCo~4.0 simulates every task; deformable objects use its flex bodies, in the same physics step.
  \item \textbf{Cameras:} All four station cameras are rendered with their full pinhole intrinsics. Scene- and ego-camera poses come from the real calibration, and wrist cameras are fitted to real images by silhouette overlap.
  \item \textbf{Rendering:} Frames come from MuJoCo's real-time OpenGL renderer, Filament (physically based, real time on a GPU), or Blender Cycles. Logged states can be re-rendered offline, which decouples physics from appearance.
  \item \textbf{Operation:} \raiden's teleoperation drives the simulated arms with real leader arms, SpaceMice, VR controllers, or the mouse. A live sim station with a browser panel sets the task and initial condition, and \texttt{rd -\kern0pt-sim} commands attach to it.
\end{itemize}

\subsection{Twin Assets}
\label{sec:twins}
Besides the masses, the objects' friction and other physical parameters were fitted by replaying real demonstrations in simulation with Astra~\cite{astra} and RoboSimStudio~\cite{robosimstudio} (\Cref{par:tuning}).
\Cref{fig:tasks} shows each task's twin below its real counterpart.

\section{Benchmark Details}
\label{app:benchmark}
\begin{figure}[tp]
  \centering
  \includegraphics[width=\linewidth]{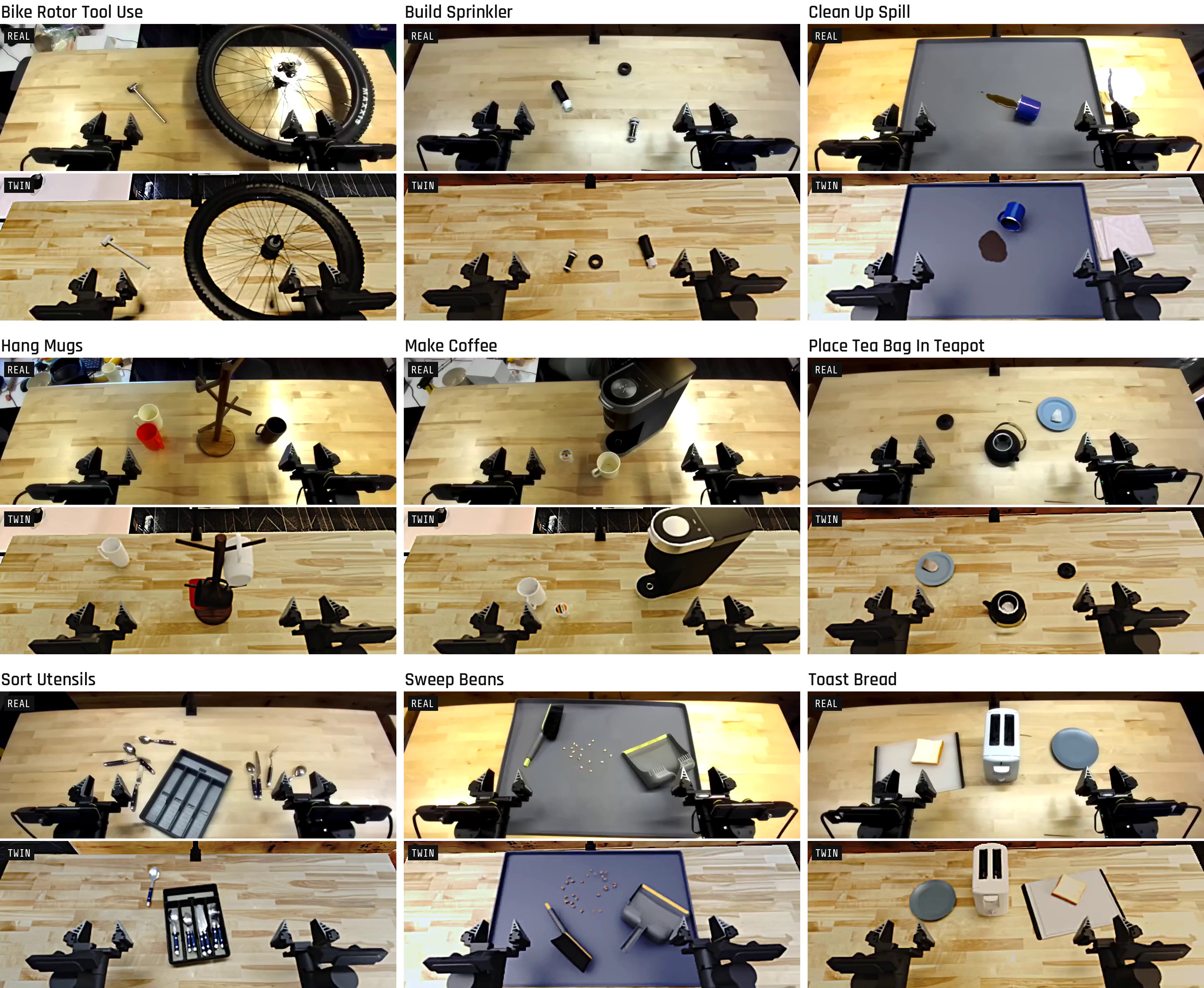}
  \caption{\textbf{Every benchmark task has a digital twin.} For each of the nine tasks, the first frame of a \textbf{real} demonstration from the ego camera (top) and the task's \textbf{twin} in \raidensim rendered from the same camera (bottom).}
  \label{fig:tasks}
\end{figure}

The nine tasks involve rigid, articulated, deformable, and granular objects and span a range of skills and horizons (\Cref{fig:tasks,tab:tasks}).

\begin{table}[t]
  \centering
  \small
  \setlength{\tabcolsep}{4pt}
  \input{tables/tasks}
  \caption{\textbf{The nine tasks cover contact-rich, deformable, and tool-use manipulation, with 200 demonstrations each.}
  \emph{Skills}: skills each task exercises.
  \emph{Station}: the station the task was collected on.
  \emph{Control}: teleoperation interfaces used (L: leader arms, SM: SpaceMouse).
  \emph{Demos}: released demonstrations, which also form the finetuning set.
  \emph{Hours}, \emph{Len}: total and mean duration of the released demonstrations.
  \emph{Objects}: objects per task; 31 are distinct.}
  \label{tab:tasks}
\end{table}

\subsection{Tasks}
\label{sec:tasks}
\begin{itemize}
  \item \textbf{BikeRotorToolUse:} tighten a bike rotor's lock ring with a tool.
  \item \textbf{BuildSprinkler:} slot the spring into the sprinkler body, screw on the cap, and set the sprinkler down.
  \item \textbf{CleanUpSpill:} move a mug aside, wipe the spill with a towel, and return the towel.
  \item \textbf{HangMugs:} hang every mug on a mug tree by its handle.
  \item \textbf{MakeCoffee:} open the coffee maker's lid, insert a coffee pod, close the lid, and place the mug under the spout.
  \item \textbf{PlaceTeaBagInTeapot:} drop a tea bag into the teapot and fit the lid.
  \item \textbf{SortUtensils:} sort utensils into a divided tray by type.
  \item \textbf{SweepBeans:} sweep beans into a dustpan with a hand broom, then return the tools.
  \item \textbf{ToastBread:} toast a bread slice and move it to the plate.
\end{itemize}

\subsection{Demonstrations}
\label{sec:demos}
A demonstration lasts 45\,s on average, from 15\,s for \emph{PlaceTeaBagInTeapot} to 91\,s for \emph{SortUtensils}.
Each episode records four cameras (scene, ego, two wrists) at 30\,fps and the robot state at about 98\,Hz (\Cref{sec:recording}), plus the metadata of \Cref{sec:annotations}.
Leader-follower teleoperation was used for 1{,}587 demonstrations and SpaceMouse control for 213 (\emph{MakeCoffee} 147, \emph{SortUtensils} 64, \emph{SweepBeans} 2).

\subsection{Objects}
\label{sec:objects}
The tasks use 31 distinct objects: 22 are CAD models built from our scans (\Cref{sec:sim}), and the other nine come from LBM~\cite{lbm}.

\subsection{Language Annotations}
\label{sec:language}
Each episode stores the operator prompt recorded at collection.
For finetuning, we add five paraphrases per task.
GPT-6 Astra~\cite{astra} wrote them from ego- and wrist-camera frames of two demonstrations per task, so that the nouns match the real objects.

\section{Real-to-Sim Tuning Details}
\label{app:tuning}
Much of the gap between the twins and the stations (\Cref{par:tuning}) came from a few idiosyncrasies of the hardware, and of how a rigid-body simulator handles soft fingers and small parts, rather than from geometry or calibration.
Most of them involve the gripper. The stations' Fin Ray fingers are soft and bend around what they hold, while the simulator models them as rigid bodies; the contact model, the gripper reading reported to the policies, and the rendered fingers each compensate for part of that difference.
This section describes the idiosyncrasies that mattered and how each was handled.
Each change was first tested without a policy, by replaying real demonstrations' commands in simulation or by isolating a single contact on a bench, and then with the trained policies running closed loop on the development ICs (\Cref{par:tuning}).

\subsection{Gripper and Arm}
\label{sec:tuning-robot}
\begin{itemize}
  \item \textbf{Force-limited gripper:} the stations' gripper effort saturates for any closure error above about 1\% of its travel, so the gripper acts as a force limit of about 50\,N rather than a position servo. The simulated gripper is driven the same way, at the measured speed of up to 4.6 travels per second.
  \item \textbf{Command delay:} the real arm reaches a commanded joint position about 117\,ms later, while the simulated followers took 53\,ms. A 60\,ms command delay matches the measured lag.
  \item \textbf{Soft first touch:} with a contact as stiff at first touch as when pressed, a fast-closing finger gave a thin, light utensil a large impulse in one physics step and flung it out of the grasp. The finger contact now starts soft and reaches full stiffness 0.5\,mm in, which cut these ejections from 45\% to 3\% in an ablation, with grasps and squeeze unchanged.
  \item \textbf{Pinch rotation:} a real finger presses a held part over a patch, and the friction across that patch keeps the part from rotating in the grasp. A rigid simulated finger touches the same part at nearly a single point, which resists sliding but not rotation, so a part held away from its centre of mass swings about the pinch. The coffee pod, held by its thin rim, tilted out of the fingers after lift-off. To restore that resistance, we added rolling friction to the finger contacts: a torque opposing rotation about each contact, sized for a contact patch of about 1\,cm.
  \item \textbf{Simulated gripper reading:} the real Fin Ray fingers bend around what they hold, so the motor keeps closing after the fingertips stop, and the stations report a gripper position well below what the rigid simulated fingers reach on the same object. Policies see this reading as part of their state, so the simulated reading subtracts the deflection of a linear finger spring under the grip force. The spring's stiffness is fitted per task, and where needed per held object, so that simulated grasps report the readings the stations show for the same grasps.
\end{itemize}

\subsection{Appearance}
\label{sec:tuning-look}
\begin{figure}[t]
  \centering
  \includegraphics[height=3.2cm]{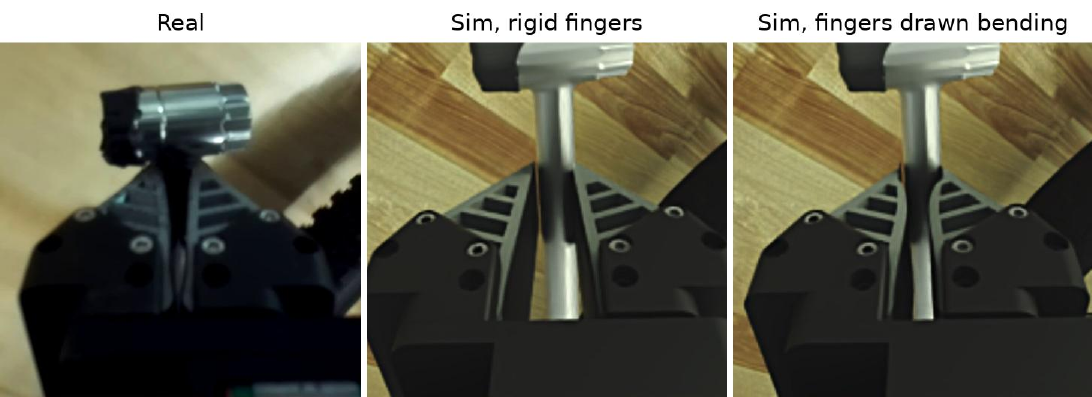}
  \caption{\textbf{Drawing the soft fingers bending closes the gap the wrist camera sees.} The holding wrist camera with the bike tool in the gripper, at a matched moment of the same initial condition: on the station (\textbf{left}), in simulation with the rigid fingers drawn as they collide (\textbf{middle}), and with the fingers drawn bending around the handle (\textbf{right}). Only the rendering differs between the middle and right columns.}
  \label{fig:finray-wrap}
\end{figure}

\begin{itemize}
  \item \textbf{Scenes:} each station's room is rendered from a Gaussian splat captured at that station, and the lighting and white balance are fitted to real camera frames. The wrist cameras also get a slight blur, since their real images are softer than a clean render.
  \item \textbf{Materials:} the colour and roughness of shiny or metallic objects, such as the utensils, the coffee maker and the bike parts, are set by matching renders to real images, since their reflections change how they look from each camera.
  \item \textbf{Deforming fingers:} because the simulated fingers are rigid, they stop one part-width apart on a held object, and the wrist camera of the holding arm sees a lit, parallel gap between them, which policies read as a missed grasp. On the stations the soft fingers close onto each other and around the part instead, meeting in a V. We therefore draw the fingers bending, in rendering only (\Cref{fig:finray-wrap}). For each frame, each finger is first drawn further closed than its rigid pose, by how far a real finger would bend under the current grip force. Where that would take the finger's contact face into the held object, the face is pushed back to the object's surface, found by casting rays from the face along its normal. The dent is spread along the face, as the finger's ribs carry it to their neighbours, and fades toward the finger's back, so the drawn finger wraps around the part as a real one does. This changes only the rendered images; the physics and contacts are untouched. The fingers are drawn at the closure given by the simulated gripper reading, so the images and the gripper state the policy receives agree.
\end{itemize}

\subsection{Per-Task Tuning}
\label{sec:tuning-tasks}
\Cref{tab:tuning-tasks} lists the parameters tuned for individual tasks. Most came from replaying real demonstrations in simulation: where a step that succeeded on the station failed in the replay at a tight fit, such as seating the coffee pod or inserting the bread slice, we widened the clearance or lowered the friction at that contact. Threads needed a different fix. Modelled as colliding geometry, a thread either jammed a cap set down straight or let a partly screwed-on cap be knocked off by a light push. We therefore replace the thread's geometry with a constraint: once a cap sits on its thread, aligned with the axis, it can only turn about that axis, and each turn moves it along the axis by the thread's pitch, as a real thread does.

\begin{table}[t]
  \centering
  \small
  \begin{tabularx}{\linewidth}{@{}>{\raggedright\arraybackslash}p{0.18\linewidth} >{\raggedright\arraybackslash}p{0.3\linewidth} >{\raggedright\arraybackslash}X@{}}
    \toprule
    \colhead{Task} & \colhead{Tuned} & \colhead{Why} \\
    \midrule
    Make Coffee & Clearance and friction between the pod and its holder & A dropped pod could catch on the holder's rim and stay there, held by friction, where the real pod gives way and drops in. \\
    Place Tea Bag In Teapot & Friction and stiffness of the teapot's contacts & The bag wedged in the infuser and held the lid up instead of sliding down. \\
    Toast Bread & Friction of the toaster slot walls & A slice that arrived slightly off line jammed at the slot instead of sliding in. \\
    Sort Utensils & Finger contact stiffness at first touch (\Cref{sec:tuning-robot}) & Closing fingers flung thin utensils out of the grasp. \\
    Build Sprinkler & Thread model: the constraint described above & Colliding thread geometry jammed the cap or let it be knocked off. \\
    Bike Rotor Tool Use & The lock ring as its own part on a thread joint, with thread friction & Modelled as part of the hub, the ring could not be turned, so the robot had nothing to tighten. \\
    Clean Up Spill & How far the drawn fingers close on the towel (rendering only) & A real towel compresses in the pinch so the fingers nearly close, while the simulated cloth keeps its thickness; the fingers are drawn closing further so the wrist camera shows them shut on the cloth, as on the station. \\
    Sweep Beans & A stiff hinge between the dust pan and its handle & Held rigidly in simulation, a slightly tilted pan rode on one corner of its lip and the beans passed under it. In the real grasp the soft fingers let the pan roll a few degrees, so its lip settles flat on the mat; the hinge gives the simulated pan the same give. \\
    \bottomrule
  \end{tabularx}
  \caption{\textbf{Parameters tuned for individual tasks and the mismatch each one addresses.}}
  \label{tab:tuning-tasks}
\end{table}

\section{Baseline Details}
\label{app:baselines}
\Cref{tab:baselines} summarizes the five baselines; their training settings are in \Cref{app:training}.

\begin{table}[t]
  \centering
  \small
  \begin{tabularx}{\linewidth}{@{}l l >{\raggedright\arraybackslash}p{3.1cm} >{\raggedright\arraybackslash}X@{}}
    \toprule
    \colhead{Baseline} & \colhead{Family} & \colhead{Inputs} & \colhead{Model} \\
    \midrule
    \pizf~\cite{pi05}               & VLA & RGB (3 views), proprio., language & 2B PaliGemma VLM + 300M flow-matching action expert; initialized from \texttt{pi05\_base} \\
    \qwenvla~\cite{vlafoundry}      & VLA & RGB (3 views), proprio., language & Qwen3-VL-2B~\cite{qwen3vl} + 24-layer flow-matching action expert, trained with VLA Foundry; $\sim$2.85B parameters \\
    \cosmospolicy~\cite{cosmos3}    & WAM & RGB (3 views), proprio., language & Cosmos 3 Nano: 16B omnimodal world model on a dense 8B transformer; predicts video and actions jointly \\
    \flexpi~\cite{flexpi}           & WAM & RGB (3 views), pointmaps, DINOv3 features, proprio., language & 6B multi-stream mixture-of-transformers: Wan-2.2-5B visual trunk~\cite{wan} + $\sim$1B action expert; any subset of visual streams at inference \\
    \aspire~\cite{aspire}           & Agentic VLM & RGB, ego-camera depth, camera calibration, end-effector state, language & System~2 of \aspire with GPT-6.2 Astra~\cite{astra} as a coding agent over perception and motion tools; no training on our data \\
    \bottomrule
  \end{tabularx}
  \caption{\textbf{The baselines span two VLAs, two WAMs, and one agentic system; only \flexpi and \aspire use 3D inputs.} \emph{Proprio.}: robot joint state.}
  \label{tab:baselines}
\end{table}

\subsection{Policies}
\label{sec:policies}

\paragraph{\pizf}
\pizf~\cite{pi05} takes three RGB views, the robot state, and language, and predicts chunks of 32 absolute joint-position commands at 30\,Hz.
Starting from the public \texttt{pi05\_base} checkpoint, we train all parameters in two stages: pretraining on public YAM data (\Cref{sec:pretraining}), then multi-task finetuning on the nine benchmark tasks (\Cref{sec:finetuning}).
At inference, the action expert integrates the flow in 10 steps.

\paragraph{\qwenvla}
VLA Foundry~\cite{vlafoundry} is TRI's open framework for LLM, VLM, and VLA training in one codebase.
Following its Foundry-Qwen3VLA recipe, a fully finetuned Qwen3-VL-2B backbone~\cite{qwen3vl} conditions a flow-matching action transformer on the features of its last layer.
The policy takes two frames per camera and predicts chunks of 19 absolute joint-position targets at 30\,Hz.
Our variant uses a 24-layer action expert ($\sim$2.85B parameters in total; \Cref{app:training}).

\paragraph{\cosmospolicy}
Cosmos~3~\cite{cosmos3} is NVIDIA's family of omnimodal world models.
They combine an autoregressive reasoner and a diffusion generator in one mixture-of-transformers.
In policy mode, the model predicts action and video tokens jointly.
Nano is the 16B model, built on a dense 8B transformer.
Its released DROID policy maps the robot state and three RGB views to 32 future absolute joint positions and auxiliary video frames.

\paragraph{\flexpi}
A 5B visual trunk initialized from Wan-2.2-5B~\cite{wan} and a $\sim$1B action expert generate an action chunk jointly with future RGB, pointmap, and DINOv3~\cite{dinov3} latents.
Its inputs are three RGB views, per-camera pointmaps lifted from depth with the intrinsics, DINOv3 features, the robot state, and language.
Each visual stream is dropped with probability 0.5 per sample during training, so one checkpoint runs with any subset of them, including RGB alone.
It predicts chunks of 32 end-effector pose targets at 30\,Hz, which the station executes through IK.

\paragraph{\aspire}
\aspire's System~2~\cite{aspire} is a coding agent that runs GPT-6.2 Astra~\cite{astra} at low reasoning effort and needs no demonstrations or task-specific training.
The agent receives the task instruction and controls the station only through tool calls.
It reads the scene with \texttt{cap\_get\_robot\_state} and \texttt{cap\_localize\_object}, which segments an object from a text query with SAM3 and lifts the mask to 3D with the ego camera's depth and calibration; the wrist cameras provide images only.
It moves with \texttt{cap\_move\_to\_pose}, \texttt{cap\_move\_synchronized} (both arms), \texttt{cap\_move\_to\_joints}, and \texttt{cap\_set\_gripper}.
Each motion is solved with \aspire's IK, resampled at 30\,Hz, and sent to the station as end-effector targets, which the station tracks with its own IK.
A typical episode is one homing call followed by a few dozen pose and gripper calls:
\begin{lstlisting}
cap_program_go_home      # both arms to the ready pose
cap_localize_object      # text query -> SAM3 mask -> 3D box from ego depth
cap_move_to_pose         # pre-grasp above the object
cap_set_gripper          # open
cap_move_to_pose         # descend
cap_set_gripper          # close
cap_move_to_pose         # lift and carry to the target
\end{lstlisting}
The agent decides when the task is done and ends the episode itself.
We run the released system unchanged and replace only its robot layer with \raiden's station interface (\Cref{sec:baselines}).

\subsection{Pretraining Data}
\label{sec:pretraining}
Before finetuning on our tasks, the four trained policies are pretrained on the two open bimanual YAM teleoperation datasets, ABC-130K~\cite{abc} and the bimanual YAM subset of MolmoAct2~\cite{molmoact2}.
Each policy uses its own processed copy and mixture (\Cref{app:training}). We describe the copy used for \pizf.

\paragraph{Format}
Both sources are converted to one LeRobot v3.0 schema that matches our own data.
Each episode holds the head and the two wrist camera streams (AV1, 256 pixels high, source aspect ratio kept) and the commanded and measured joint positions of both arms, re-stamped on a constant 30\,Hz grid.
Actions are 14-D absolute commanded joint positions (six joints and a gripper per arm), with joints in radians and the gripper opening in $[0,1]$.

\paragraph{Quality gates}
The conversion flags episodes with sped-up playback, nearly static episodes, episodes shorter than 150 frames, and failed video decodes, but does not delete them.
The gates flag 3{,}590 of 32{,}246 MolmoAct2 episodes, almost all for sped-up playback, and 2 of 131{,}251 ABC-130K episodes.
The \pizf pretraining run uses every converted episode outside the validation split, including the flagged ones.

\paragraph{Split and sampling}
The training set has 163k episodes and 463M frames ($\sim$4.3k hours): 131k episodes over 201 tasks from ABC-130K ($\sim$84\% of the frames) and 32k episodes over 34 tasks from MolmoAct2 ($\sim$16\%).
The official ABC-130K validation split (1{,}671 episodes) and 323 MolmoAct2 episodes are held out.
Batches are drawn in proportion to frame counts, and the normalization statistics are computed over all training frames.

\subsection{Finetuning}
\label{sec:finetuning}
Each learned baseline is finetuned as one multi-task policy on all nine tasks, using the 200 demonstrations per task (\Cref{sec:demos}) and their language annotations (\Cref{sec:language}).
Finetuning uses real data only; the twins serve for evaluation, except in the agentic-data experiment (\Cref{sec:aspire-data}).
For \pizf, the policy sees the ego and both wrist cameras and trains on all 200 episodes of every task, starting from the pretrained checkpoint and reusing its normalization statistics.

\section{Training Settings}
\label{app:training}

\subsection{\texorpdfstring{\pizf}{pi0.5} Pretraining}
\begin{table}[H]
  \centering
  \small
  \begin{tabularx}{\linewidth}{@{}lX@{}}
    \toprule
    \colhead{Data} & ABC-130K (201 tasks, $\sim$84\% of frames) + MolmoAct2 (34 tasks, $\sim$16\%); 163k episodes, 463M frames, $\sim$4.3k hours \\
    \colhead{Mixture} & Frame-proportional \\
    \colhead{Action} & 14-D absolute commanded joint positions; chunk of 32 targets at 30\,Hz \\
    \colhead{Images} & 3 views, $224\times224$, aspect-preserving pad \\
    \colhead{Model} & \texttt{pi05\_base}, full finetuning; states and actions normalized by their 1st and 99th percentiles to $[-1,1]$; EMA decay 0.99 \\
    \colhead{Optimization} & Batch size 384; 66.7k steps (25.6M samples); AdamW, gradient clipping at 1.0; LR $2.5\times10^{-5}$, 1k warmup, cosine to $2.5\times10^{-6}$ \\
    \colhead{Compute} & $24\times$A100 (three 8-GPU nodes), $\sim$44 hours \\
    \bottomrule
  \end{tabularx}
  \caption{\textbf{\pizf pretraining: all parameters are trained on $\sim$4.3k hours of public bimanual YAM data.}}
  \label{tab:pi05-pretrain}
\end{table}

\subsection{\texorpdfstring{\pizf}{pi0.5} Finetuning}
\begin{table}[H]
  \centering
  \small
  \begin{tabularx}{\linewidth}{@{}lX@{}}
    \toprule
    \colhead{Data} & The nine benchmark tasks, 200 successful episodes each (1{,}800 episodes, 2.37M frames at 30\,fps); no validation holdout \\
    \colhead{Initialization} & Final pretraining checkpoint (\Cref{tab:pi05-pretrain}); pretraining normalization statistics reused \\
    \colhead{Sampling} & Task share proportional to (frame count)$^{0.5}$ \\
    \colhead{Action} & 14-D absolute commanded joint positions; chunk of 32 targets at 30\,Hz \\
    \colhead{Proprio} & 14-D measured joint positions: [left joints 0--5, left gripper, right joints 0--5, right gripper]; grippers in $[0,1]$, 1 = open \\
    \colhead{Images} & Ego, left-wrist and right-wrist cameras; station videos ($1280\times720$) re-encoded to $456\times256$ (aspect kept), resized to $224\times224$ by the trainer \\
    \colhead{Optimization} & 10 epochs (185.5k steps at batch size 128); LR $3.5\times10^{-5}$, 2k warmup, cosine to $3.5\times10^{-6}$; bfloat16; EMA decay 0.99 \\
    \colhead{Language} & Prompt drawn uniformly from the task instruction and its five paraphrases \\
    \colhead{Inference} & 10 flow steps \\
    \colhead{Compute} & $8\times$H100, $\sim$2 days \\
    \bottomrule
  \end{tabularx}
  \caption{\textbf{\pizf finetuning: one multi-task policy trained for 10 epochs on all 1{,}800 demonstrations.}}
  \label{tab:pi05-finetune}
\end{table}

\subsection{\qwenvla Pretraining}
\begin{table}[H]
  \centering
  \small
  \begin{tabularx}{\linewidth}{@{}lX@{}}
    \toprule
    \colhead{Data} & MolmoAct2 bimanual YAM ($\sim$39.5M windows) + ABC-130K v2 (194 tasks, $\sim$325.5M windows) \\
    \colhead{Mixture} & Uniform over datasets (1:1) \\
    \colhead{Action} & 14-D absolute commanded joint positions; 1 past + 19 future steps at 30\,Hz \\
    \colhead{Proprio} & 14-D measured joint positions \\
    \colhead{Images} & 3 views $\times$ 2 frames ($t{-}1$, $t_0$); 256 tokens/frame; random $224\times224$ crop + color jitter \\
    \colhead{Model} & Qwen3-VL-2B backbone (fully finetuned) + 24-layer flow-matching action expert; $\sim$2.85B params \\
    \colhead{Optimization} & Batch size 1024; 97.7k steps (100M samples); LR $5\times10^{-5}$, 1k warmup, cosine to 0; AdamW; bfloat16; no EMA \\
    \colhead{Normalization} & Per-timestep 1--99 percentile, centered to $[-1,1]$ \\
    \colhead{Compute} & $32\times$H100, $\sim$2.6 days \\
    \bottomrule
  \end{tabularx}
  \caption{\textbf{\qwenvla pretraining: 100M samples from an equal mixture of MolmoAct2 and ABC-130K.}}
  \label{tab:qwen-pretrain}
\end{table}

\subsection{\qwenvla Finetuning}
\begin{table}[H]
  \centering
  \small
  \begin{tabularx}{\linewidth}{@{}lX@{}}
    \toprule
    \colhead{Data} & The nine benchmark tasks, 200 successful episodes each (1{,}800 episodes); no validation holdout \\
    \colhead{Initialization} & Final pretraining checkpoint (\Cref{tab:qwen-pretrain}), weights only \\
    \colhead{Action} & 14-D absolute commanded joint positions; chunk of 19 targets at 30\,Hz \\
    \colhead{Images} & 3 views $\times$ 2 frames ($t{-}1$, $t_0$); random $224\times224$ crop and color jitter \\
    \colhead{Language} & Prompt drawn from the recorded instruction and its paraphrases; one paraphrase held out \\
    \colhead{Optimization} & Batch size 256; 90k steps (23.0M samples, $\sim$10 epochs); AdamW, gradient clipping at 1.0; LR $1\times10^{-5}$, 300 warmup steps, cosine to 0; bfloat16; EMA decay 0.999 \\
    \colhead{Normalization} & Per-timestep 1--99 percentile, centered to $[-1,1]$ \\
    \colhead{Inference} & 10 flow steps; the first 8 actions of each chunk are executed \\
    \colhead{Compute} & $8\times$H100, $\sim$61 hours \\
    \bottomrule
  \end{tabularx}
  \caption{\textbf{\qwenvla finetuning: one multi-task policy trained for about 10 epochs, executing 8 of 19 predicted actions.}}
  \label{tab:qwen-finetune}
\end{table}

\subsection{\cosmospolicy Finetuning}
\begin{table}[H]
  \centering
  \small
  \begin{tabularx}{\linewidth}{@{}lX@{}}
    \toprule
    \colhead{Data} & The nine benchmark tasks, 200 successful episodes each (1{,}800 episodes); no validation holdout \\
    \colhead{Initialization} & Cosmos~3 checkpoint pretrained for 200k steps on the public YAM data (\Cref{sec:pretraining}) \\
    \colhead{Inputs} & Ego and both wrist cameras in one 16:9 mosaic; 33-frame windows at 30\,fps; one observed frame per camera conditions the prediction; 14-D measured joint positions \\
    \colhead{Action} & 14-D absolute joint positions; chunk of 32 targets at 30\,Hz \\
    \colhead{Language} & Prompt drawn from the recorded instruction and its paraphrases; text dropout 0.1 \\
    \colhead{Optimization} & Batch size 256; 90{,}560 iterations (10 epochs of windows); LR $7.5\times10^{-5}$; bfloat16 \\
    \colhead{Inference} & 2 denoising steps with a timestep shift of 5; guidance scale 1.0; video latents are not decoded; the first 16 actions of each chunk are executed \\
    \colhead{Compute} & $32\times$H100 (four 8-GPU nodes), $\sim$60 hours \\
    \bottomrule
  \end{tabularx}
  \caption{\textbf{\cosmospolicy finetuning: 10 epochs on the nine tasks, with 2 denoising steps at inference.}}
  \label{tab:cosmos-finetune}
\end{table}

\subsection{\flexpi Finetuning}
\begin{table}[H]
  \centering
  \small
  \begin{tabularx}{\linewidth}{@{}lX@{}}
    \toprule
    \colhead{Data} & The nine benchmark tasks, 200 successful episodes each (1{,}800 episodes); no validation holdout \\
    \colhead{Initialization} & \flexpi checkpoint pretrained for 660k steps on the public YAM data with RGB and depth (\Cref{sec:pretraining}) \\
    \colhead{Inputs} & Three cameras at $512\times288$; 33-frame windows; DINOv3 features at temporal stride 2; pointmaps from depth up to 2\,m \\
    \colhead{Action} & End-effector poses (position, 6-D rotation, and gripper per arm) relative to the current pose; chunk of 32 targets at 30\,Hz \\
    \colhead{Modality dropout} & Each visual stream, pointmaps included, is dropped with probability 0.5 per sample \\
    \colhead{Optimization} & Batch size 144; 169{,}490 steps (10 epochs); LR $1\times10^{-4}$, cosine; weight decay 0.01; bfloat16 \\
    \colhead{Normalization} & 1st and 99th percentiles pooled over frames \\
    \colhead{Inference} & 4 denoising steps; RGB, DINOv3, and pointmap inputs present, no visual futures generated; each chunk of 32 actions is executed at 30\,Hz through IK \\
    \bottomrule
  \end{tabularx}
  \caption{\textbf{\flexpi finetuning: 10 epochs with every visual stream dropped half of the time, so one checkpoint runs with any subset of inputs.}}
  \label{tab:flexpi-finetune}
\end{table}

\section{Additional Results}
\label{app:results}

\subsection{Per-Task Real and Simulated Evaluation Results}
\label{app:results-sim-real}

\begin{figure}[H]
  \centering
  \includegraphics[width=\linewidth]{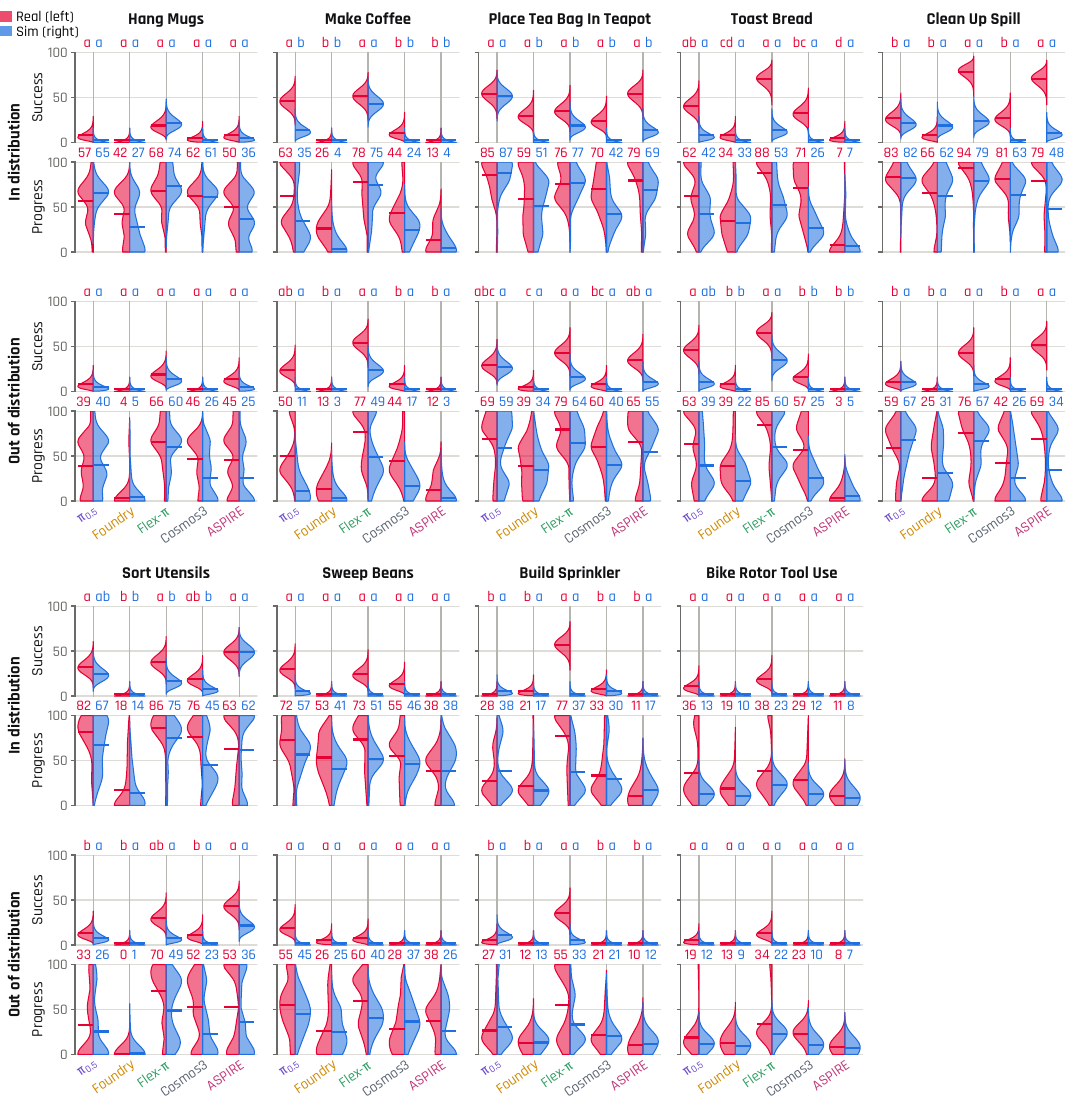}
  \caption{\textbf{Per-task success rate and rubric progress of every policy, on the real stations and in the twins.} Each column is one task, evaluated on
  the same 35 initial conditions on the real stations and in \raidensim. Top to bottom: success rate
  and rubric progress in distribution (\textbf{ID}), then the same out of distribution (\textbf{OOD}). \textbf{Real} rollouts are
  on the left half of each violin and \textbf{simulated} ones on the right; ticks mark means. Success violins
  are the posterior Beta$(1{+}s,\,1{+}n{-}s)$ of each policy's success rate, where a rollout succeeds
  when it completes every rubric stage; the letters above each half are a compact letter display
  within that world, and policies sharing a letter are not statistically separated (pairwise two-sided
  Barnard exact tests, Bonferroni-corrected, 95\%). Progress violins show the fraction of rubric
  stages completed per rollout, with the mean (\%) above each half.}
  \label{fig:per-task-violins}
\end{figure}

\begin{figure}[H]
  \centering
  \includegraphics[width=\linewidth]{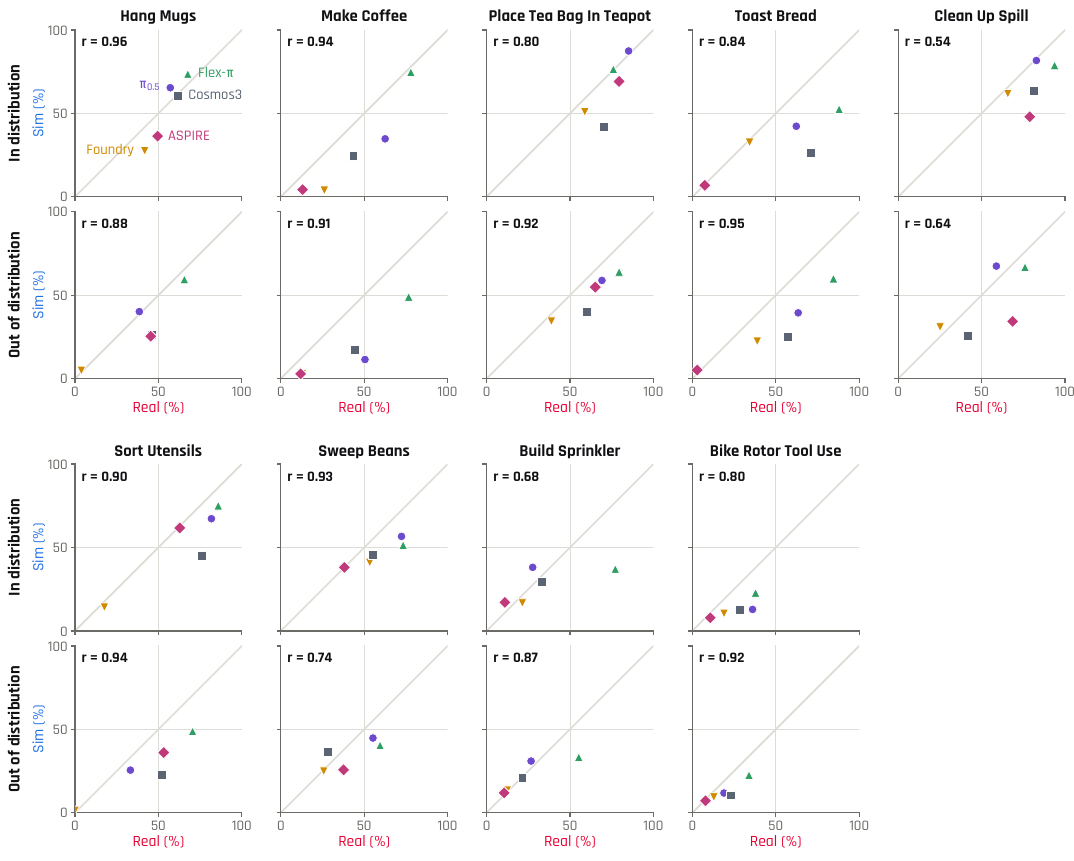}
  \caption{\textbf{Simulated and real progress agree on most tasks: $r \geq 0.80$ on seven of the nine
  tasks in distribution and $r \geq 0.87$ on seven out of distribution.}
  Each column is one task, in distribution (\textbf{top}) and out of distribution (\textbf{bottom}). Each point is one
  policy's mean rubric progress over the task's 35 initial conditions, on the real stations ($x$) and
  in \raidensim ($y$); the gray line is $y = x$. $r$ is the Pearson correlation over the five
  policies. Averaged over the nine tasks, $r = 0.82$ ID and $0.86$ OOD. Colors and markers identify
  the policies as in \Cref{fig:main-results}, and are labelled in the first panel.}
  \label{fig:per-task-correlation}
\end{figure}

\Cref{tab:main-results} lists the numbers behind \Cref{fig:main-results} for each task, in
distribution and out of distribution, on all 35 initial conditions per task and policy.
\Cref{fig:per-task-violins} shows the per-task distributions behind them: each policy's success-rate
posterior and rubric progress, on the real stations and in the twins.
\Cref{fig:per-task-correlation} plots each policy's simulated against real mean progress for every
task, with that task's Pearson $r$ over the five policies; these per-task values average to the mean
per-task $r$ of $0.82$ in distribution and $0.86$ out of distribution.

\begin{table}[H]
  \centering
  \footnotesize
  \setlength{\tabcolsep}{3pt}
  \input{tables/main_results}
  \caption{\textbf{\flexpi has the highest mean real success and progress, and the twins keep the
  order of all five policies by mean progress, in and out of distribution.} Success / rubric progress
  (\%) per task on the 35 initial conditions of each setting, in distribution (\textbf{top}) and out of
  distribution (\textbf{bottom}), on the real stations and zero-shot in the twins, with the same ICs on both
  sides; a rollout succeeds when it completes every rubric stage. Bold: best policy per task in each
  world. Each \emph{Mean} row averages its block's columns over the nine tasks. In each task row, $r$
  is the Pearson correlation between the five policies' real and simulated mean progress on that task,
  and MMRV their mean maximum rank violation; in the \emph{Mean} rows these are the averages over
  tasks ($r = 0.82$ ID, $0.86$ OOD).}
  \label{tab:main-results}
\end{table}

\subsection{Effect of Rendering on Sim-Real Agreement}
\label{app:render-backend}

\begin{figure}[t]
  \centering
  \includegraphics[width=1.0\linewidth]{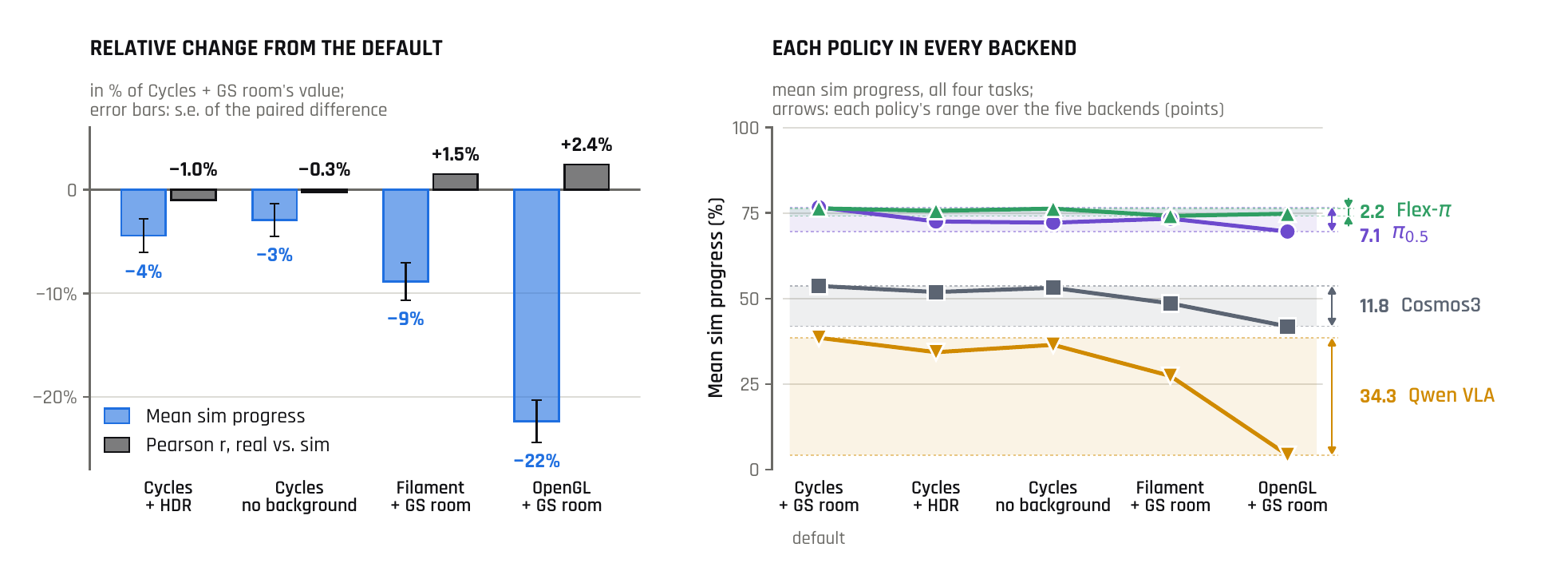}
  \caption{\textbf{Sim-real agreement is robust to the
  rendering backend.} Each column is one backend: Cycles with the Gaussian-splat room (default), Cycles with an HDR
  panorama, Cycles with no background, Filament, and MuJoCo OpenGL. \textbf{Top, correlation:} Pearson $r$
  between simulated and real task progress (mean over tasks, 90\% interval). \textbf{Middle, simulated progress:} mean
  simulated task progress over four tasks (dashed tick: default backend). \textbf{Bottom, per policy:} real
  vs.\ simulated mean progress per policy. Correlation and policy ranking are preserved across
  backends ($r$ = 0.88--0.91), while absolute progress drops from 61.3\% to 47.6\% under OpenGL.}
  \label{fig:render-backend}
\end{figure}

\begin{figure}[t]
  \centering
  \includegraphics[width=1.0\linewidth]{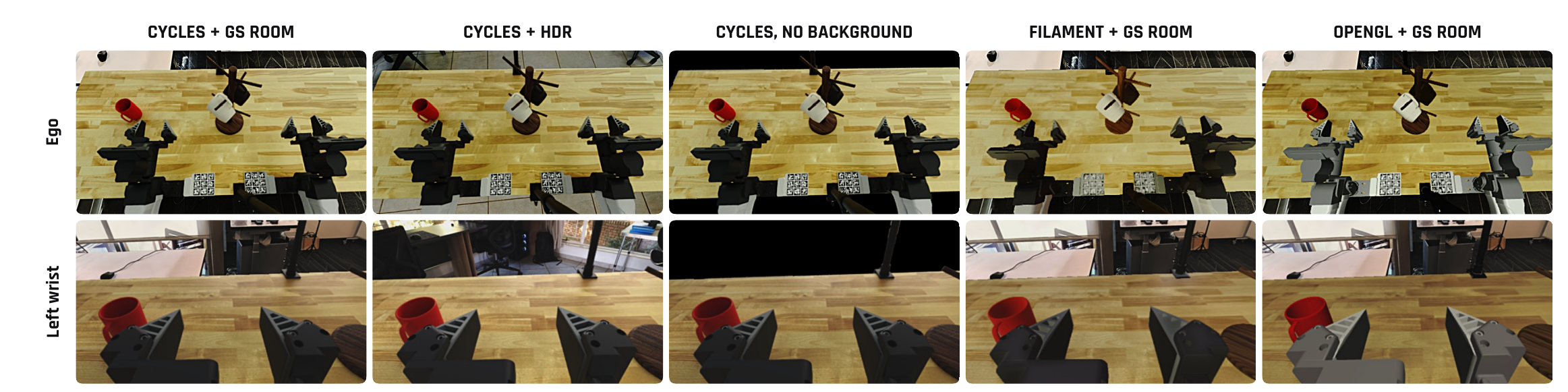}
  \caption{\textbf{What each rendering backend shows the policy.} The ego (\textbf{top}) and left wrist (\textbf{bottom}) cameras' first
  frames of the same initial condition (\emph{HangMugs}) in each of the five configurations of
  \Cref{fig:render-backend}, after the camera processing, as the policy receives them.}
  \label{fig:render-frames}
\end{figure}

We repeat the in-distribution evaluation of four tasks (140 ICs,
35 per task) under five rendering configurations, changing only
the renderer and the background while holding the physics, ICs,
and policy settings fixed:
(i)~path-traced Blender Cycles with the Gaussian-splat room (our
default),
(ii)~Cycles with an HDR panorama,
(iii)~Cycles with no background,
(iv)~the Filament rasterizer with the splat room, and
(v)~MuJoCo's OpenGL rasterizer with the splat room.
\Cref{fig:render-backend} shows each configuration's success
rate and sim-real correlation.

The renderer matters more than the background. The four trained
policies reach 61.3\% mean progress under the default
configuration, 55.9\% under Filament, and 47.6\% under MuJoCo
OpenGL, while replacing the splat room with an HDR panorama or
removing the background gives 58.6\% and 59.5\%. Despite these
shifts in absolute performance, agreement with real evaluation
remains strong in every configuration, with Pearson correlations
of 0.88--0.91 on the three tasks with real comparisons
(\Cref{fig:render-backend}), and the overall ranking of the four
policies is essentially unchanged. The only reversal is between
\flexpi and \pizf under the default configuration, whose real
progress differs by only 0.3 points (73.7\% vs.\ 73.4\%). This
subset of tasks differs from the nine-task evaluation in
\Cref{sec:exp-correlation}, where the default twins do order the
two correctly.

%% file: tables/tasks.tex
\begin{tabular}{@{}l l l l r r r r@{}}
\toprule
\colhead{Task} & \colhead{Skills} & \colhead{Station} & \colhead{Control} & \colhead{Demos} & \colhead{Hours} & \colhead{Len (s)} & \colhead{Objects} \\
\midrule
BikeRotorToolUse & precision, tool use & B & L & 200 & 2.1 & 38 & 5 \\
BuildSprinkler & assembly, precision & A & L & 200 & 3.9 & 71 & 4 \\
CleanUpSpill & deformable, wiping & A & L & 200 & 2.1 & 37 & 3 \\
HangMugs & multi-object, precision & B & L & 200 & 2.3 & 41 & 4 \\
MakeCoffee & articulated, insertion & B & L, SM & 200 & 2.7 & 49 & 3 \\
PlaceTeaBagInTeapot & deformable, precision & A & L & 200 & 0.8 & 15 & 3 \\
SortUtensils & multi-object, sorting & C & L, SM & 200 & 5.0 & 91 & 4 \\
SweepBeans & granular, tool use & A & L, SM & 200 & 2.1 & 39 & 4 \\
ToastBread & articulated, insertion & A & L & 200 & 1.3 & 23 & 4 \\
\midrule
\textbf{Total} (9 tasks) & & & & 1800 & 22.4 & 45 & 34 \\
\bottomrule
\end{tabular}

%% file: tables/main_results.tex
\begin{tabular}{@{}l@{\hspace{6pt}}>{\centering\arraybackslash}p{1.0cm}@{\hspace{4pt}}>{\centering\arraybackslash}p{1.0cm}@{\hspace{8pt}}>{\centering\arraybackslash}p{1.0cm}@{\hspace{4pt}}>{\centering\arraybackslash}p{1.0cm}@{\hspace{8pt}}>{\centering\arraybackslash}p{1.0cm}@{\hspace{4pt}}>{\centering\arraybackslash}p{1.0cm}@{\hspace{8pt}}>{\centering\arraybackslash}p{1.0cm}@{\hspace{4pt}}>{\centering\arraybackslash}p{1.0cm}@{\hspace{8pt}}>{\centering\arraybackslash}p{1.0cm}@{\hspace{4pt}}>{\centering\arraybackslash}p{1.0cm}@{\hspace{16pt}}>{\centering\arraybackslash}p{1.15cm}@{\hspace{4pt}}>{\centering\arraybackslash}p{1.15cm}@{}}
\toprule
 & \multicolumn{2}{>{\centering\arraybackslash}b{\dimexpr 2\dimexpr 1.0cm\relax + 4pt\relax}}{\colhead{\pizf}} & \multicolumn{2}{>{\centering\arraybackslash}b{\dimexpr 2\dimexpr 1.0cm\relax + 4pt\relax}}{\colhead{\qwenvla}} & \multicolumn{2}{>{\centering\arraybackslash}b{\dimexpr 2\dimexpr 1.0cm\relax + 4pt\relax}}{\colhead{\flexpi}} & \multicolumn{2}{>{\centering\arraybackslash}b{\dimexpr 2\dimexpr 1.0cm\relax + 4pt\relax}}{\colhead{\cosmospolicy}} & \multicolumn{2}{>{\centering\arraybackslash}b{\dimexpr 2\dimexpr 1.0cm\relax + 4pt\relax}}{\colhead{\aspire}} & \multicolumn{2}{>{\centering\arraybackslash}b{\dimexpr 2.3cm + 4pt\relax}}{\textit{Sim--real agreement}} \\
\cmidrule(lr){2-3} \cmidrule(lr){4-5} \cmidrule(lr){6-7} \cmidrule(lr){8-9} \cmidrule(lr){10-11} \cmidrule(lr){12-13}
\colhead{Task} & Real & Sim & Real & Sim & Real & Sim & Real & Sim & Real & Sim & $r$ & MMRV \\
\midrule
\multicolumn{13}{@{}l}{\textit{In distribution}} \\
\addlinespace[1pt]
Mugs & 6/57 & 0/65 & 0/42 & 0/27 & \textbf{17}/\textbf{68} & \textbf{20}/\textbf{74} & 3/62 & 0/61 & 6/50 & 3/36 & 0.96 & 0.018 \\
Coffee & 46/63 & 11/35 & 0/26 & 0/4 & \textbf{51}/\textbf{78} & \textbf{43}/\textbf{75} & 9/44 & 0/24 & 0/13 & 0/4 & 0.94 & 0.052 \\
Tea bag & \textbf{54}/\textbf{85} & \textbf{51}/\textbf{87} & 29/59 & 0/51 & 34/76 & 17/77 & 23/70 & 0/42 & \textbf{54}/79 & 11/69 & 0.80 & 0.059 \\
Toast & 40/62 & 6/42 & 6/34 & 0/33 & \textbf{71}/\textbf{88} & \textbf{11}/\textbf{53} & 31/71 & 0/26 & 3/7 & 0/7 & 0.84 & 0.163 \\
Spill & 26/83 & 20/\textbf{82} & 6/66 & 17/62 & \textbf{80}/\textbf{94} & \textbf{23}/79 & 26/81 & 0/63 & 71/79 & 9/48 & 0.54 & 0.096 \\
Utensils & 31/82 & 23/67 & 0/18 & 0/14 & 37/\textbf{86} & 14/\textbf{75} & 17/76 & 6/45 & \textbf{49}/63 & \textbf{49}/62 & 0.90 & 0.053 \\
Beans & \textbf{29}/72 & \textbf{3}/\textbf{57} & 0/53 & 0/41 & 23/\textbf{73} & 0/51 & 11/55 & 0/46 & 0/38 & 0/38 & 0.93 & 0.004 \\
Sprinkler & 0/28 & \textbf{3}/\textbf{38} & 3/21 & 0/17 & \textbf{57}/\textbf{77} & 0/37 & 6/33 & \textbf{3}/30 & 0/11 & 0/17 & 0.68 & 0.251 \\
Bike & 9/36 & 0/13 & 0/19 & 0/10 & \textbf{17}/\textbf{38} & 0/\textbf{23} & 0/29 & 0/12 & 0/11 & 0/8 & 0.80 & 0.000 \\
\cmidrule(l){1-13}
\emph{Mean} & 27/63 & 13/54 & 5/38 & 2/29 & \textbf{43}/\textbf{75} & \textbf{14}/\textbf{60} & 14/58 & 1/39 & 20/39 & 8/32 & 0.82 & 0.078 \\
\midrule
\multicolumn{13}{@{}l}{\textit{Out of distribution}} \\
\addlinespace[1pt]
Mugs & 6/39 & 3/40 & 0/4 & 0/5 & \textbf{17}/\textbf{66} & \textbf{11}/\textbf{60} & 0/46 & 0/26 & 11/45 & 3/25 & 0.88 & 0.045 \\
Coffee & 23/50 & 0/11 & 0/13 & 0/3 & \textbf{54}/\textbf{77} & \textbf{23}/\textbf{49} & 6/44 & 0/17 & 0/12 & 0/3 & 0.91 & 0.027 \\
Tea bag & 29/69 & \textbf{26}/59 & 3/39 & 0/34 & \textbf{43}/\textbf{79} & 14/\textbf{64} & 6/60 & 0/40 & 34/65 & 9/55 & 0.92 & 0.000 \\
Toast & 46/63 & 9/39 & 6/39 & 0/22 & \textbf{66}/\textbf{85} & \textbf{34}/\textbf{60} & 14/57 & 0/25 & 0/3 & 0/5 & 0.95 & 0.000 \\
Spill & 9/59 & \textbf{9}/\textbf{67} & 0/25 & 0/31 & 43/\textbf{76} & 6/\textbf{67} & 11/42 & 0/26 & \textbf{51}/69 & 0/34 & 0.64 & 0.154 \\
Utensils & 11/33 & 6/26 & 0/0 & 0/1 & 29/\textbf{70} & 6/\textbf{49} & 9/52 & 0/23 & \textbf{43}/53 & \textbf{20}/36 & 0.94 & 0.077 \\
Beans & \textbf{17}/55 & 0/\textbf{45} & 3/26 & 0/25 & 6/\textbf{60} & 0/40 & 0/28 & 0/37 & 0/38 & 0/26 & 0.74 & 0.055 \\
Sprinkler & 3/27 & \textbf{9}/31 & 0/12 & 0/13 & \textbf{34}/\textbf{55} & 3/\textbf{33} & 0/21 & 0/21 & 0/10 & 0/12 & 0.87 & 0.000 \\
Bike & 3/19 & 0/12 & 0/13 & 0/9 & \textbf{11}/\textbf{34} & 0/\textbf{22} & 0/23 & 0/10 & 0/8 & 0/7 & 0.92 & 0.017 \\
\cmidrule(l){1-13}
\emph{Mean} & 16/46 & 7/37 & 1/19 & 0/16 & \textbf{34}/\textbf{67} & \textbf{11}/\textbf{49} & 5/42 & 0/25 & 16/34 & 3/23 & 0.86 & 0.042 \\
\bottomrule
\end{tabular}